\documentclass{article}

\usepackage{microtype}
\usepackage{graphicx}
\usepackage{array,booktabs,longtable,multirow}
\usepackage{amsmath,amssymb}
\PassOptionsToPackage{hyphens}{url}
\usepackage{hyperref}
\usepackage[preprint]{icml2027}
\hypersetup{pdfsubject={Preprint}}

\DeclareMathSizes{7.5}{7}{5}{5}

\icmltitlerunning{FinJev: Multi-Task Financial Risk Scoring}

\newcommand{\finjev}{\textsc{FinJev}}
\newcommand{\jfb}{\textsc{JevFinBench}}
\newcommand{\riskp}{p_{\theta}(Y=1\mid x,q)}
\newcommand{\correspondingemail}{\texttt{xyfan@link.cuhk.edu.hk}}

\makeatletter
\newcommand{\preprintaffiliation}[1]{%
  \textsuperscript{\arabic{@affil#1}}\csname @affilname\arabic{@affil#1}\endcsname}
\newcommand{\printPreprintNotice}{%
  \global\icml@noticeprintedtrue
  {\small\noindent\Notice@String\par}}
\makeatother

\definecolor{questionback}{HTML}{EEF3FA}
\definecolor{questionframe}{HTML}{7D9BC1}
\newsavebox{\questioncontent}
\newenvironment{questionbox}[1]{%
  \par\smallskip\noindent
  \setlength{\fboxsep}{6pt}\setlength{\fboxrule}{0.6pt}%
  \begin{lrbox}{\questioncontent}%
  \begin{minipage}{\dimexpr\linewidth-2\fboxsep-2\fboxrule\relax}%
  \small\textbf{#1}\par\smallskip\ignorespaces
}{%
  \end{minipage}\end{lrbox}%
  \fcolorbox{questionframe}{questionback}{\usebox{\questioncontent}}%
  \par\smallskip
}

\begin{document}

\twocolumn[
\icmltitle{FinJev: A System One Model for Multi-Task Financial Risk Scoring}

\icmlsetsymbol{corresponding}{*}
\begin{icmlauthorlist}
\icmlauthor{Yaodong Yang}{swufe,cuhk}
\icmlauthor{Hongyao Tang}{tju}
\icmlauthor{Yi Ma}{sxu}
\icmlauthor{Xingyu Fan}{cuhk,corresponding}\\
\icmlauthor{Li Huang}{swufe}
\icmlauthor{Weixun Wang}{independent}
\icmlauthor{Jinpeng Li}{cuhk}
\icmlauthor{Yang Yu}{cuhk}
\icmlauthor{Tianpei Yang}{nju}
\end{icmlauthorlist}
\icmlaffiliation{swufe}{School of Computing and Artificial Intelligence, Southwestern University of Finance and Economics}
\icmlaffiliation{cuhk}{The Chinese University of Hong Kong}
\icmlaffiliation{tju}{Tianjin University}
\icmlaffiliation{sxu}{Shanxi University}
\icmlaffiliation{independent}{Independent Researcher}
\icmlaffiliation{nju}{Nanjing University}
\icmlcorrespondingauthor{Xingyu Fan}{\correspondingemail}
\icmlkeywords{financial risk, probabilistic prediction, calibration, language models}

{\centering\small
\preprintaffiliation{swufe}\par
\preprintaffiliation{cuhk}\enspace \preprintaffiliation{tju}\enspace \preprintaffiliation{sxu}\enspace \preprintaffiliation{independent}\enspace \preprintaffiliation{nju}\par
\smallskip
\texttt{yydapple@gmail.com}, \texttt{tanghongyao@tju.edu.cn}, \texttt{mayi@sxu.edu.cn}\par
\correspondingemail, \texttt{lihuang@swufe.edu.cn}, \texttt{wxwang@tju.edu.cn}\par
\texttt{jinpeng.li@cair-cas.org.hk}, \texttt{yangyu@cse.cuhk.edu.hk}, \texttt{tianpei.yang@nju.edu.cn}\par
\smallskip
\mbox{\textsuperscript{*}Corresponding author}
\hspace{1.2em}%
\href{https://github.com/CNDOTA/FinJev}{\mbox{\raisebox{-.2\height}{\includegraphics[height=10pt]{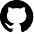}}\,GitHub Code}}
\hspace{1.2em}%
\href{https://huggingface.co/datasets/dongal/JevFinBench}{\mbox{\raisebox{-.2\height}{\includegraphics[height=10pt]{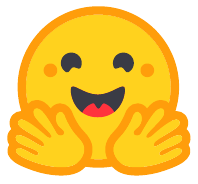}}\,Hugging Face Data}}
\hspace{1.2em}%
\href{https://huggingface.co/dongal/FinJev-9B}{\mbox{\raisebox{-.2\height}{\includegraphics[height=10pt]{figures/hugging-face.pdf}}\,Hugging Face Model}}\par}
\vskip 0.1in
\begin{abstract}
In financial risk assessment, analysts can review only a fraction of cases, so they rely on automated risk scoring to decide which cases to review first. Large language models can support this process by leveraging world knowledge to interpret customer profiles and activity records. However, building a domain-specific decision model that reliably estimates event probabilities across diverse risk tasks and prioritizes cases under limited review budgets remains a central challenge. To solve it, we present \finjev{}, a System One language decision model for financial risk scoring. First, we construct \jfb{}, a unified benchmark with 39,914 test cases across 31 financial risk tasks, covering binary and ordered outcomes in a common case-and-question format. Second, we jointly fine-tune Clef-Flash (9B) across these tasks using a multi-term loss tailored to binary and ordered outcomes. Third, we design budget-aware GRPO to improve recall under limited review budgets. On binary tasks, joint fine-tuning raises macro ROC-AUC from 0.6449 for Clef-Flash to 0.7805. On ordered tasks, it reduces macro NLL from 1.1718 to 0.8340. At a 10\% review budget, macro recall rises from 22.52\% for Clef-Flash to 38.49\% after joint fine-tuning and 39.10\% after budget-aware GRPO. Furthermore, \finjev{} transfers to two held-out data sources.
\end{abstract}

{\centering
\begin{minipage}{\textwidth}
\centering
\captionsetup{type=figure}
\includegraphics[width=.95\linewidth]{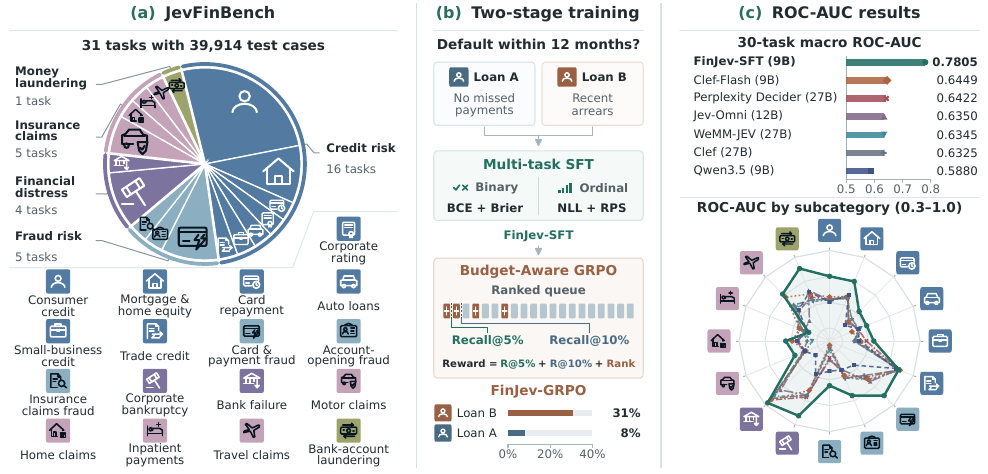}
\caption{\textbf{From risk estimates to review priorities.} (a) \jfb{} covers 31 tasks in five risk categories. (b) Multi-task SFT and Budget-Aware GRPO. Queue reward sums recall at 5\% and 10\% and a linear rank term. Plus signs mark positives. Loan scores are illustrative. (c) Macro ROC-AUC across 30 binary tasks and by subcategory for SFT and baselines.}
\label{fig:overview}
\end{minipage}\par}
\vskip 0.04in
\printPreprintNotice
]

\clearpage

\section{Introduction}
\label{sec:intro}

When assessing financial risk, analysts typically have limited review capacity, so they use risk scores to decide which cases to review first. For example, a borrower with recent overdue payments may be ranked ahead of a borrower who has consistently paid on time (Figure~\ref{fig:overview}(b)). The estimated probability itself also matters when lenders use a threshold to decide which cases to review. If a lender sets a 10\% review threshold for twelve-month default risk, an estimate of just 8\% would leave a high-risk loan out of the review queue. Effective risk scoring therefore requires both reliable rankings and accurate event probabilities \citep{bcbs2005validation,bcbs2022irb}.

The evidence a model needs depends on the event it scores. Loan default draws on repayment history, payment fraud draws on transaction activity, and insurance claims draw on policy and portfolio information. Conventional financial risk scoring often relies on task-specific predictors such as XGBoost with engineered features, limiting the transfer of fitted models across tasks with different features or prediction targets \citep{bahnsen2016fraudfeatures,bussmann2021creditrisk}. Recent work has adapted LLMs to specific financial risk tasks involving corporate credit events \citep{wu2026creditr1} and credit card fraud \citep{lin2026creditcardfraud}. However, building a single model that estimates calibrated probabilities across heterogeneous tasks and generalizes to unseen data sources remains a central challenge. 

To address it, we present \finjev{}, a System One language decision model for multi-task financial risk scoring with calibrated probabilities and effective rankings. Given a financial case and a risk question, the model returns event probabilities in one forward pass. Building such a model requires a unified training dataset covering both binary and ordered outcomes across diverse financial risk tasks. To support training and evaluation of \finjev{}, we construct \jfb{}, a unified benchmark that pairs financial risk questions with observed outcomes across 31 in-domain tasks spanning five risk categories (Figure~\ref{fig:overview}(a)). For questions with yes or no options, we evaluate how well the model ranks cases, estimates event probabilities, and captures positive cases at fixed review budgets. For questions with ordered options, we evaluate the predicted probability distributions over severity or rating levels.

Next, we train \finjev{} by adapting Clef-Flash (9B) \citep{cloudflare2026clef}, a general language decision model, to financial risk scoring through multi-task supervised fine-tuning (SFT). Specifically, we tailor the loss to each type of financial outcome. Binary outcomes supervise event probabilities, while exact or interval-valued labels supervise distributions over severity or rating levels. However, case-level SFT does not explicitly optimize how many positive cases analysts can identify at a fixed review budget. We propose budget-aware Group Relative Policy Optimization (GRPO) to move more positive cases into the top 5\% and 10\% of the review list.

Across 30 binary tasks, \finjev{}-SFT raises macro ROC-AUC from 0.6449 to 0.7805 relative to its base model Clef-Flash. Across the 11 tasks with ordered questions, \finjev{}-SFT reduces macro NLL from 1.1718 to 0.8340 relative to Clef-Flash (Table~\ref{tab:ordinal}). Moreover, it improves recall across two held-out data sources. At a 10\% review budget, \finjev{}-GRPO raises macro recall from 38.49\% after SFT to 39.10\%. Our contributions are summarized as follows:
\begin{itemize}
\item \textbf{Benchmark.} We construct \jfb{}, a unified benchmark with 39,914 test cases across 31 financial risk tasks in a common case-and-question format covering binary events and ordered outcomes (Section~\ref{sec:data}).
\item \textbf{Model.} We develop \finjev{} through a two-stage training framework. First, multi-task SFT calibrates event probabilities and distributions over ordered risk levels. Second, budget-aware GRPO further optimizes review recall under limited review budgets (Section~\ref{sec:method}).
\item \textbf{Evaluation.} \finjev{}-SFT improves risk ranking, probability estimation, and review recall over general decision models, and surpasses task-specific methods (e.g., XGBoost) in macro ROC-AUC. It also transfers to held-out data sources. \finjev{}-GRPO further improves recall at fixed review budgets (Section~\ref{sec:experiments}).
\end{itemize}

\section{JevFinBench}
\label{sec:data}

In this section, we describe how to construct \jfb{}, including task definition and question construction (Section~\ref{sec:dataset-construction}) and the evaluation protocol (Section~\ref{sec:evaluation-protocol}).

\subsection{Dataset construction}
\label{sec:dataset-construction}

We collect records with observed outcomes from loan, card, payment, company, bank, and insurance datasets. Each task is defined by the financial outcome to be predicted (e.g., loan default, fraud, or an insurance claim), allowing records from different datasets or cohorts to be grouped into the same task. For example, the motor liability portfolios from Belgium and the Netherlands both provide cases for predicting whether a policy will incur a claim. We organize the resulting tasks into five risk categories: credit risk, fraud risk, financial distress, insurance claims, and money laundering. Table~\ref{tab:training-data} in Appendix~\ref{app:sources} lists the datasets and their prediction targets.

Each case consists of a structured financial record and one or more associated questions. For example, a loan record can support questions about both default (binary question) and repayment severity (ordered question). Each question specifies what to predict, the allowed answers, and the prediction horizon where applicable. For a binary question, the label records whether the event occurred. For an ordered question, the label gives a severity level, a rating grade, or a range consistent with the observed outcome. We divide the data into training, validation, and test sets and check for record overlap between them (Appendix~\ref{app:audit}).

The training set covers 31 tasks. We sample 252,936 cases per epoch from the training pool, and the three epochs together cover 518,590 distinct training cases (Appendix~\ref{app:sampling}). The main test set contains 39,914 cases across 31 tasks and 17 subcategories (Table~\ref{tab:risktypes}). Each of the 39,616 cases in the 30 binary tasks has a Yes/No question, and 298 corporate credit rating cases have a six-grade rating question. In ten repayment tasks, 7,350 of the cases with a Yes/No question also have a repayment severity question. Together, these 39,914 test cases yield 47,264 questions. We hold out the French motor liability portfolio and CardSim from training and validation as unseen data sources.

\subsection{Unified evaluation protocol}
\label{sec:evaluation-protocol}

To control evaluation cost, we cap each task's test set at 2,000 cases and retain all cases in smaller tasks. We evaluate all models on the same test cases. For binary tasks above the cap, we retain at least 100 positive cases when available so that rare outcomes remain represented.

Because sampling can change the proportion of positive cases, we use inverse sampling weights to compute ranking, probability quality, and review recall metrics within each source (Appendix~\ref{app:capped-test}). For binary questions, we obtain task-level metrics by averaging across the available data sources with equal weight, and then compute macro-averages across the 30 binary tasks. For ordered questions, NLL is the negative logarithm of the probability assigned to the observed level. When the label is an interval, we sum the probabilities of all levels in that interval before taking the logarithm. For exact labels, we also report the normalized ranked probability score (RPS), which averages squared errors in the predicted probability that the outcome is at or below a given level. The ordered macro-average gives equal weight to repayment severity and corporate credit rating (Section~\ref{sec:paired-setup}).

\section{Method}
\label{sec:method}

In this section, we present the two-stage training framework of \finjev{}. We first introduce the risk scoring formulation and question types (Section~\ref{sec:risk-scoring}), followed by multi-task SFT for probability estimation (Section~\ref{sec:sft-loss}) and budget-aware GRPO for review recall optimization (Section~\ref{sec:budget-rl}). We denote the model after SFT as \finjev{} (\finjev{}-SFT) and its post-trained variant as \finjev{}-GRPO.

\subsection{Risk scoring and question types}
\label{sec:risk-scoring}

\finjev{} scores a financial case $x$ together with its questions in one forward pass. For each question $q$ with $K$ candidate answers, the model produces one logit per answer. Let $\theta$ denote the model parameters. Given case $x$ and question $q$, applying softmax to the answer logits $z_0,\ldots,z_{K-1}$ gives the predicted probability of candidate answer $k$ as $p_{\theta}(k\mid x,q)=\exp(z_k)/\sum_{j=0}^{K-1}\exp(z_j)$. For a binary risk event, we use the probability of \emph{Yes} as the risk score. For an ordered outcome, we retain the probability of every level.

\finjev{} uses two question formats from the Jev interface \citep{typesafeworkflow}, \texttt{noul} for binary events and \texttt{score} for ordered outcomes. We show training examples below. Appendix~\ref{app:task-qa} gives per-task examples and a complete request.

\paragraph{\texttt{noul} questions.}
A \texttt{noul} question asks whether a specified risk event occurs. This format covers 30 training tasks and 30 in-domain test tasks, with $\riskp$ representing the predicted event probability.

\begin{questionbox}{Binary risk events (\texttt{noul})}
\textbf{Example 1 of \texttt{noul} (account-opening fraud)}\par
\textbf{Q.} Is this bank account opening application fraudulent?
\par\textbf{A.} Yes.
\par\smallskip
\textbf{Example 2 of \texttt{noul} (mortgage risk)}\par
\textbf{Q.} Will this mortgage become 90 or more days delinquent or end in a foreclosure or short sale within two years of the first payment?
\par\textbf{A.} No.
\end{questionbox}

\paragraph{\texttt{score} questions.}
A \texttt{score} question asks about an outcome on an ordered scale. We use this format for repayment severity and corporate credit rating. Repayment severity has four levels, from on-time repayment (level~1) through late payment without confirmed default (level~2) and default with full recovery (level~3) to default with credit loss (level~4). A repayment case can include a \texttt{noul} question about default and a \texttt{score} question about repayment severity. Corporate credit rating uses six ordered grades from AAA or AA to CCC or below.

\begin{questionbox}{Ordered outcomes (\texttt{score})}
\textbf{Example 1 of \texttt{score} (loan repayment)}\par
\textbf{Q.} How will the repayment of this credit turn out?
\par\textbf{A.} Level~4 (default with credit loss).
\par\smallskip
\textbf{Example 2 of \texttt{score} (corporate credit rating)}\par
\textbf{Q.} Which credit rating will the agency assign to this company?
\par\textbf{A.} BBB.
\end{questionbox}

\subsection{Multi-task supervised fine-tuning}
\label{sec:sft-loss}

We jointly fine-tune a single model to learn predictive patterns shared across financial risk tasks \citep{wei2022finetuned,zhao2024layer}. For example, past arrears can inform predictions of mortgage default, repayment severity, and credit card delinquency. Datasets may describe past arrears in different ways, such as by reporting the number of late payments or the number of days past due. Representing each record as structured text lets one language model use this shared evidence, while the question specifies which outcome to predict \citep{xie2023pixiu}.

We fine-tune Clef-Flash (9B) \citep{cloudflare2026clef} with LoRA adapters \citep{hu2022lora} on the language-decoder projections and keep the original weights frozen. We tailor the loss to the type of observed financial outcome. For binary events, binary cross-entropy (BCE) and Brier loss supervise event probability estimation. For an ordinal outcome, interval NLL penalizes low total probability on the observed level or range. When the label is exact, RPS penalizes probability assigned farther from the observed level more heavily.

\subsubsection{Binary event probability estimation}
The binary cross-entropy loss is defined as
\begin{equation}
s_{\mathrm{BCE}}(x,q)=-\bar y\log p-(1-\bar y)\log(1-p).
\label{eq:binary}
\end{equation}
For \texttt{noul}, $p$ is the predicted probability of \emph{Yes}, and $\bar y$ is the fraction of observed \emph{Yes} outcomes for the same input. In the account-opening example in Section~\ref{sec:risk-scoring}, the observed answer is \emph{Yes} \citep{jesus2022turning}, so $\bar y=1$. Predicted fraud probabilities of 1\% and 60\% give BCE losses of $4.61$ and $0.51$, respectively. The second prediction incurs a smaller loss because it assigns a higher probability to the observed outcome.
The Brier training loss is defined as
\begin{equation}
s_{\mathrm{Brier}}(x,q)=(p-\bar y)^2.
\label{eq:brier-loss}
\end{equation}
In the second \texttt{noul} example in Section~\ref{sec:risk-scoring}, the answer to the mortgage question is \emph{No}, so $\bar y=0$. Predicted probabilities of $0.1$ and $0.2$ give Brier losses of $0.01$ and $0.04$, respectively. The first prediction has a smaller Brier loss because its probability of \emph{Yes} is closer to zero.

BCE and Brier loss both use the observed event frequency $\bar y$ as their target. BCE strongly penalizes predictions that assign very low probability to observed outcomes. We add Brier loss to give explicit weight to squared probability error, which assigns the same penalty to equally large overestimates and underestimates.

\subsubsection{Ordered outcome prediction}
The interval negative log-likelihood (NLL) is defined as
\begin{equation}
s_{\mathrm{NLL}}(x,q)
=-\sum_i\omega_i\log\!\left(\sum_{k=k_i^{\min}}^{k_i^{\max}}p_k\right).
\label{eq:interval}
\end{equation}
Interval NLL penalizes low total probability on the levels allowed by an observed label. We index the candidate levels by $k$, starting at zero, so repayment level~1 corresponds to $k=0$. For each level, $p_k=p_{\theta}(k\mid x,q)$ is the model's predicted probability. For a given input, $i$ indexes the distinct observed labels, and $\omega_i$ is the fraction of observations with label $i$. The bounds $k_i^{\min}$ and $k_i^{\max}$ are the first and last level indices allowed by label $i$. For each observed label, we sum the probabilities of its allowed levels and take the negative logarithm. We then average these losses across labels, weighting each by its observed frequency.

For example, a Fannie Mae mortgage record can show that the loan defaulted before the lender knows how much it will recover. The label then allows levels~3 and~4, giving $k_i^{\min}=2$ and $k_i^{\max}=3$ \citep{fanniemaeloans}. With a single observed label covering levels~3 and~4, its weight is 1 and the loss depends on the combined probability $p_2+p_3$ \citep{heitjan1991coarse}. If the model assigns $0.5$ to level~3 and $0.2$ to level~4, the total is $0.7$ and the loss is $-\log(0.7)\approx0.36$. If the model assigns $0.1$ to level~3 and $0.2$ to level~4, the total is $0.3$ and the loss is $-\log(0.3)\approx1.20$. The first prediction has a smaller loss because it assigns a higher total probability to the two levels allowed by the label.
For exact labels, we add RPS to penalize probability assigned to levels far from the observed level. The RPS loss is defined as
\begin{equation}
\mbox{\small$\displaystyle
s_{\mathrm{RPS}}(x,q)=
{\textstyle\sum\limits_{i:k_i^{\min}=k_i^{\max}}}\tfrac{\omega_i}{K-1}
{\textstyle\sum\limits_{k=0}^{K-2}}
\Bigl({\textstyle\sum\limits_{j=0}^{k}}p_j-\mathbf 1_{k_i^{\min}\le k}\Bigr)^2.
$}
\label{eq:rps}
\end{equation}
For an exact label $i$, $k_i^{\min}=k_i^{\max}$ gives the index of the observed level. For each level index $k$, the sum $\sum_{j=0}^{k}p_j$ is the predicted probability that the outcome is at or below that level. The indicator $\mathbf{1}_{k_i^{\min}\le k}$ equals $1$ if the observed outcome is at or below the same level and $0$ otherwise. RPS takes the squared difference between the prediction and this target \citep{gneiting2007strictly}.

For a four-level outcome, we compute squared errors for the predicted probabilities of level~1, level~2 or below, and level~3 or below. At level~4, both the predicted cumulative probability and the cumulative target equal $1$, yielding zero squared error. The factor $1/(K-1)$ averages the squared errors over the first $K-1$ levels, and the outer sum weights each exact label by its frequency $\omega_i$. Interval NLL uses the total probability assigned to the observed level or range. For exact labels, RPS accounts for how far the remaining probability lies from the observed level.

In the loan repayment example (Example~1 of \texttt{score} in Section~\ref{sec:risk-scoring}), the observed outcome is level~4. The target is therefore zero for each of the three cumulative probabilities of repayment severity at or below levels~1, 2, and 3. Two predictions that both assign $0.6$ to level~4 have the same NLL. If the remaining $0.4$ goes to level~3, the four level probabilities are $p_0=0$, $p_1=0$, $p_2=0.4$, and $p_3=0.6$. The three conditions then have probabilities $0$, $0$, and $0.4$, giving an RPS of $0.4^2/3\approx0.053$. If the remaining $0.4$ goes to level~1, the four level probabilities are $p_0=0.4$, $p_1=0$, $p_2=0$, and $p_3=0.6$. All three conditions include level~1, so each has probability $0.4$ and the RPS is $0.160$. The second prediction has a higher loss because placing the remaining probability on level~1, farther from the correct level~4, makes all three squared errors nonzero.

\subsubsection{Total training loss}
The batch loss for component $m$ is defined as
\begin{equation}
\mathcal{L}_m
=\frac{1}{|\mathcal B|}\sum_{x\in\mathcal B}
\frac{1}{|A(x)|}\sum_{q\in A(x)}s_m(x,q).
\label{eq:case-loss}
\end{equation}
For each loss component $m$, we first average over the supervised questions $A(x)$ of each case $x$, and then over all cases in the training batch $\mathcal B$. A loan with both default and severity labels therefore has the same total weight as a loan with only a default label. For each question, we include only the loss terms that apply to its question type and observed label. For example, a binary question contributes only BCE, Brier, and KL losses.

We minimize the weighted sum of these batch losses.
\begin{equation}
\resizebox{.88\columnwidth}{!}{$\displaystyle
\mathcal{L}_{\mathrm{SFT}}=\mathcal{L}_{\mathrm{BCE}}+\mathcal{L}_{\mathrm{NLL}}
+\lambda_{\mathrm{Brier}}\mathcal{L}_{\mathrm{Brier}}
+\lambda_{\mathrm{RPS}}\mathcal{L}_{\mathrm{RPS}}
+\lambda_{\mathrm{KL}}\mathcal{L}_{\mathrm{KL}}.
$}
\label{eq:total-loss}
\end{equation}
BCE and NLL serve as the primary losses for binary and ordinal outcomes, respectively. The coefficients $\lambda_m$ control the relative contributions of the auxiliary losses. We set $\lambda_{\mathrm{Brier}}=\lambda_{\mathrm{RPS}}=0.5$ to give the squared-error penalties a secondary role. Brier penalizes errors in the event probability, and RPS accounts for how far the predicted mass lies from the observed category. We use the Kullback--Leibler (KL) divergence from the model's predicted answer distribution to that of the frozen backbone, with $\lambda_{\mathrm{KL}}=0.02$. Appendix~\ref{app:training} gives the training configuration.

\subsection{Budget-aware GRPO}
\label{sec:budget-rl}

Multi-task SFT estimates event probabilities for individual cases. In practice, analysts need to identify as many positive cases as possible within a limited review budget. We therefore introduce budget-aware GRPO to optimize recall directly at two review budgets.

\subsubsection{Budget-aware reward}

The reward combines recall at two review budgets with a linear rank term. For a queue of $N$ cases, let $\bar y_t$ denote the fraction of observations with a positive outcome for the case at rank $t$. For a review budget $b\in(0,1)$, recall $R(b)$ is the sum of $\bar y_t$ over the first $\lfloor bN\rfloor$ positions, divided by the sum of $\bar y_t$ across the entire queue, i.e., $\sum_{t=1}^{N}\bar y_t$.

Review capacity varies across financial screening settings. We therefore reward recall at two budgets, 5\% and 10\%. However, recall yields a reward change only when cases cross a review cutoff. For a queue of 128 cases, the two budgets cover the first six and twelve positions. Moving a positive case from rank 13 to 12 past a negative case increases $R(10\%)$, whereas moving it from 14 to 13 leaves both recalls unchanged. To provide a learning signal for improvements outside the review list, we add a rank term to the final reward $r$ as
\begin{equation}
r=R(5\%)+R(10\%)
  +\frac{\sum_{t=1}^{N}\bar y_t\,\frac{N-t}{N-1}}{\sum_{t=1}^{N}\bar y_t}.
\label{eq:budget-reward}
\end{equation}
The rank weight $\frac{N-t}{N-1}$ decreases from one at the first position to zero at the last, incentivizing positive cases to move ahead. If a queue has no positive cases, we set its reward to zero.

\subsubsection{Risk ranking policy}

Under deterministic sorting, changing risk scores without changing the ranking leaves the reward unchanged, providing no gradient for updating the model. For example, raising the score of the top-ranked case from 0.60 to 0.70 leaves the queue and reward unchanged. We therefore sample rankings from the Plackett--Luce distribution \citep{oosterhuis2021ranking} and update the model to assign higher probabilities to rankings with greater rewards. Let $s_i$ denote the difference between the Yes and No logits for case $i$. Ranking cases by $s_i$ is equivalent to ranking them by their predicted event probabilities. Given the cases already selected, the policy chooses the next case from the remaining set $U_t$ with probability
\begin{equation}
\pi_\theta(i\mid U_t)
=\frac{\exp(s_i/\tau)}{\sum_{j\in U_t}\exp(s_j/\tau)}.
\label{eq:ranking-policy}
\end{equation}
We remove the selected case and repeat until all $N$ cases have been ranked. This policy allows us to sample alternative orderings of the same queue and compute the probability of each ranking choice. Lowering the temperature $\tau$ concentrates the samples around the model's score order.

\begingroup

\begin{table*}[t]
\centering
\small
\caption{\textbf{Risk scoring performance on 30 binary tasks.} Intervals for macro ROC-AUC use 1,000 stratified bootstrap resamples of cases grouped by identical input within source (Appendix~\ref{app:resampling}). R@5\% and R@10\% denote recall at the corresponding review budgets.}
\label{tab:main}
\setlength{\tabcolsep}{3pt}
\begin{tabular*}{\textwidth}{@{\extracolsep{\fill}}lrrrrrrr@{}}
\toprule
Model & ROC-AUC $\uparrow$ [95\% CI] & AP $\uparrow$ & Brier $\downarrow$ & NLL $\downarrow$ & ECE $\downarrow$ & R@5\% $\uparrow$ & R@10\% $\uparrow$\\
\midrule
\finjev{} (9B) & \textbf{0.7805} [0.7714, 0.7899] & \textbf{0.4156} & \textbf{0.0689} & \textbf{0.2302} & \textbf{0.0338} & \textbf{26.33\%} & \textbf{38.49\%}\\
Clef-Flash (9B) & 0.6449 [0.6334, 0.6562] & 0.2171 & 0.2043 & 0.6328 & 0.2526 & 11.94\% & 22.52\%\\
Perplexity Decider (27B) & 0.6422 [0.6295, 0.6540] & 0.2204 & 0.1803 & 0.5586 & 0.2420 & 12.85\% & 21.17\%\\
Jev-Omni (12B) & 0.6350 [0.6226, 0.6468] & 0.2124 & 0.2362 & 0.9792 & 0.2661 & 12.68\% & 20.57\%\\
WeMM-JEV (27B) & 0.6345 [0.6221, 0.6455] & 0.2203 & 0.2050 & 0.6641 & 0.2615 & 14.33\% & 21.32\%\\
Clef (27B) & 0.6325 [0.6197, 0.6442] & 0.2154 & 0.2292 & 0.7270 & 0.2757 & 13.42\% & 22.00\%\\
Qwen3.5 (9B) & 0.5880 [0.5707, 0.6036] & 0.2065 & 0.2149 & 0.6199 & 0.3077 & 9.38\% & 17.10\%\\
\bottomrule
\end{tabular*}
\end{table*}

\subsubsection{Group relative policy optimization}

We use GRPO \citep{shao2024deepseekmath} to compare alternative rankings of the same queue. We sample 128 rankings and divide them into eight groups of 16. Within each group, we standardize the reward $r_g$ of ranking $g$ (Equation~\ref{eq:budget-reward}) to obtain its advantage $A_g=(r_g-\bar r_g)/\sigma_g$, where $\bar r_g$ and $\sigma_g$ are the mean and population standard deviation of rewards in its group. We apply the same advantage $A_g$ to all $N$ choices in ranking $g$.

For each choice at position $t$ of ranking $g$, $\pi_\theta$ and $\pi_{\mathrm{old}}$ are its conditional probabilities under the current and sampling policies, respectively. We define the clipped policy loss as
\begin{equation}
\resizebox{.88\columnwidth}{!}{$\displaystyle
\mathcal L_{\mathrm{GRPO}}=-\frac{1}{GN}\sum_{g=1}^{G}\sum_{t=1}^{N}
\min\biggl(\frac{\pi_\theta}{\pi_{\mathrm{old}}}A_g,
\operatorname{clip}\left(\frac{\pi_\theta}{\pi_{\mathrm{old}}},1-\epsilon,1+\epsilon\right)A_g\biggr).
$}
\label{eq:budget-grpo}
\end{equation}
Here $G$ is the total number of sampled rankings, and $\epsilon=0.2$ is the clipping parameter. Clipping limits the incentive to change a choice's probability too far in one update \citep{schulman2017ppo}. We initialize GRPO from \finjev{}-SFT and use a frozen copy of that checkpoint as the KL reference. The total reinforcement learning loss is
\begin{equation}
\mathcal L_{\mathrm{RL}}=\mathcal L_{\mathrm{GRPO}}+
\lambda_{\mathrm{KL}}\mathcal L_{\mathrm{KL}}.
\label{eq:budget-total}
\end{equation}
We set $\lambda_{\mathrm{KL}}=0.02$. Only binary questions contribute to ranking rewards. The KL term applies to both question types. Appendix~\ref{app:budget-training} gives the training details.

\section{Experiments}
\label{sec:experiments}

We first evaluate \finjev{} on binary and ordered questions (Section~\ref{sec:paired-setup}) and then examine probability calibration across risk categories (Section~\ref{sec:task-analysis}). Next, we compare \finjev{} with task-specific tabular models (Section~\ref{sec:tabular-comparison}) and investigate the benefits of multi-task fine-tuning (Section~\ref{sec:single-task-comparison}). Finally, we evaluate generalization to held-out sources (Section~\ref{sec:ood-evaluation}) and examine the effect of budget-aware GRPO on review recall (Section~\ref{sec:budget-results}).

\subsection{Overall performance}
\label{sec:paired-setup}

The metrics below evaluate binary and ordered predictions.

\begin{itemize}
\item \textbf{Binary ranking.} The area under the receiver operating characteristic curve (ROC-AUC) measures the probability that a randomly selected positive observation receives a higher score than a randomly selected negative observation. Average precision (AP) summarizes precision across score thresholds, weighting precision at each threshold by the increase in recall.
\item \textbf{Binary probability quality.} Brier score averages the squared error in Equation~\ref{eq:brier-loss} over binary observations, using each observed label as the target. NLL measures the average negative log-probability assigned to the observed outcome (Equation~\ref{eq:binary}). Expected calibration error (ECE) averages the absolute difference between mean predicted probabilities and observed event frequencies across 15 equal-width bins, weighting each bin by its share of observations \citep{guo2017calibration}.
\item \textbf{Ordered probability quality.} Interval NLL penalizes low total probability assigned to the observed level or range (Equation~\ref{eq:interval}). For exact labels, normalized RPS averages squared errors in the predicted probabilities that the outcome is at or below each level (Equation~\ref{eq:rps}).
\item \textbf{Review recall.} R@5\% and R@10\% measure the fraction of positive observations captured by reviewing the highest-scored 5\% or 10\% of weighted observations within each data source, respectively.
\end{itemize}

\begin{table}[htbp]
\centering
\scriptsize
\caption{\textbf{Performance on ordered outcomes.} Macro averages repayment severity and corporate credit rating equally.}
\label{tab:ordinal}
\setlength{\tabcolsep}{1.15pt}
\begin{tabular*}{\columnwidth}{@{\extracolsep{\fill}}lrrrrrr@{}}
\toprule
 & \multicolumn{2}{c}{Severity} & \multicolumn{2}{c}{Credit rating} & \multicolumn{2}{c}{Macro}\\
\cmidrule(lr){2-3}\cmidrule(lr){4-5}\cmidrule(l){6-7}
Model & NLL & RPS & NLL & RPS & NLL & RPS\\
\midrule
\finjev{} (9B) & \textbf{0.2588} & \textbf{0.1990} & \textbf{1.4093} & \textbf{0.1031} & \textbf{0.8340} & \textbf{0.1511}\\
Perplexity Decider (27B) & 0.5375 & 0.3383 & 1.5359 & 0.1229 & 1.0367 & 0.2306\\
WeMM-JEV (27B) & 0.5899 & 0.3406 & 1.4882 & 0.1178 & 1.0391 & 0.2292\\
Clef (27B) & 0.6352 & 0.3491 & 1.4671 & 0.1133 & 1.0512 & 0.2312\\
Clef-Flash (9B) & 0.7226 & 0.4246 & 1.6209 & 0.1325 & 1.1718 & 0.2786\\
Qwen3.5 (9B) & 0.5505 & 0.3774 & 1.9779 & 0.1536 & 1.2642 & 0.2655\\
Jev-Omni (12B) & 1.1719 & 0.3760 & 1.8201 & 0.1349 & 1.4960 & 0.2554\\
\bottomrule
\end{tabular*}
\end{table}

\paragraph{Binary outcomes.}
We compare \finjev{} after supervised fine-tuning with its original Clef-Flash (9B) backbone. For both models, we evaluate the probabilities returned for the same set of test questions. Qwen3.5 (9B) \citep{qwen35}, Clef (27B), WeMM-JEV (27B) \citep{wemmjev}, Perplexity Decider v1.2 (27B) \citep{perplexity2026deciderv12}, and Jev-Omni (12B) \citep{jevomni} score the same questions using their released scoring interfaces. Appendix~\ref{app:qwen-finetuning} additionally reports results for Qwen3.5 (9B) fine-tuned on the same training data as \finjev{}.

\finjev{} improves macro ROC-AUC by 13.56 percentage points over Clef-Flash and achieves higher macro ROC-AUC than all general decision model baselines (Table~\ref{tab:main}). At review budgets of 5\% and 10\%, \finjev{} captures 26.33\% and 38.49\% of positive cases on average, compared with 11.94\% and 22.52\% for Clef-Flash, respectively. Figure~\ref{fig:in-domain-by-task} reports results by task. Appendix~\ref{app:categories} reports ranking and recall results by risk category (Table~\ref{tab:paired-diagnostics}).

\begin{figure*}[t]
\centering
\includegraphics[width=\textwidth]{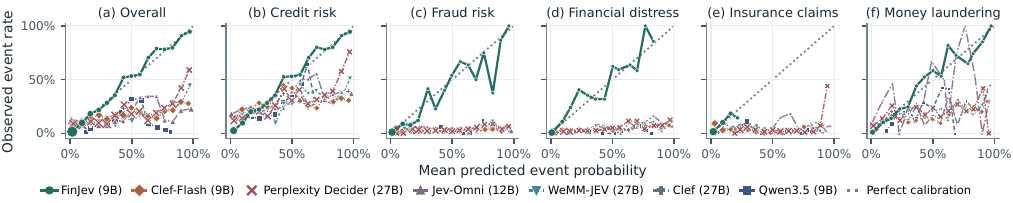}
\caption{\textbf{Reliability of event probabilities for the seven models in Table~\ref{tab:main}.} Panel (a) pools all 30 binary test tasks. Panels (b)--(f) show the five risk categories. Each panel weights its tasks equally and weights sources equally within each task. Each point shows the weighted mean prediction and observed event rate within a bin. Marker size indicates the number of test questions per bin.}
\label{fig:event-calibration}
\end{figure*}

\paragraph{Ordered outcomes.}
We evaluate 7,350 repayment severity questions and 298 corporate rating questions. We reuse reference-model predictions after verifying identical inputs and labels. We compute RPS on 775 exact repayment labels from five tasks and all corporate credit rating labels. We average scores across sources within each task, then across eligible tasks for each outcome type. The \texttt{score} macro weights both targets equally.

As shown in Table~\ref{tab:ordinal}, \finjev{} achieves the lowest NLL and RPS on both repayment severity and corporate credit rating. On repayment cases with an exact severity label, RPS falls from 0.4246 for Clef-Flash to 0.1990 for \finjev{}. This reduction indicates more accurate estimates of the probability that repayment reaches or exceeds a given severity level. Figure~\ref{fig:ordinal-by-task} in Appendix~\ref{app:per-task} reports the individual task scores. Appendix~\ref{app:loss-ablation} reports ablations of the four supervised loss terms on binary and ordered tasks.

\subsection{Probability calibration across risk categories}
\label{sec:task-analysis}

A lower ECE indicates that mean predicted probabilities more closely match observed event rates. As shown in Table~\ref{tab:main}, fine-tuning reduces macro ECE from 0.2526 to 0.0338 across the 30 binary tasks. Mean ECE decreases in all five risk categories (Table~\ref{tab:paired-diagnostics} in Appendix~\ref{app:categories}). For example, it falls from 0.2720 to 0.0583 for credit risk and from 0.2659 to 0.0122 for fraud detection.

Figure~\ref{fig:event-calibration} shows that \finjev{}'s predicted probabilities generally align more closely with observed event rates than those of the six baselines across risk categories. Insurance claims are relatively rare, with observed event rates below 4\% in four of the five tasks. Consistent with these low event rates, \finjev{} assigns probabilities of 10\% or less to 90.5\% of insurance cases, resulting in a narrower reliability curve.

\subsection{Comparison with tabular models}
\label{sec:tabular-comparison}

\begin{table}[htbp]
\centering
\footnotesize
\caption{\textbf{Comparison with tabular models.} Metrics are macro averages over the same 30 binary tasks and test cases.}
\label{tab:tabular-specialists}
\setlength{\tabcolsep}{2pt}
\begin{tabular*}{\columnwidth}{@{\extracolsep{\fill}}lrrrrr@{}}
\toprule
Model & AUC $\uparrow$ & AP $\uparrow$ & Brier $\downarrow$ & R@5\% $\uparrow$ & R@10\% $\uparrow$\\
\midrule
\finjev{} (9B) & \textbf{0.7805} & \textbf{0.4156} & \textbf{0.0689} & 26.33\% & \textbf{38.49\%}\\
TabPFN v2 & 0.7601 & 0.4062 & 0.0752 & \textbf{26.57\%} & 36.34\%\\
LightGBM & 0.7600 & 0.3844 & 0.0784 & 25.70\% & 36.24\%\\
XGBoost & 0.7507 & 0.3751 & 0.0822 & 24.73\% & 35.03\%\\
\bottomrule
\end{tabular*}
\end{table}

To evaluate the competitiveness of a unified financial risk scoring model, we compare \finjev{} with two gradient-boosted tree models, XGBoost and LightGBM \citep{chen2016xgboost,ke2017lightgbm,wang2020smallbusiness}, and the tabular foundation model TabPFN v2 \citep{hollmann2025tabpfn}. For each binary task, we train XGBoost and LightGBM separately using the same sampled training cases as \finjev{}. TabPFN v2 receives up to 10,000 labeled rows from the corresponding training pool as in-context examples. All models score the same test cases with the same evaluation weights (Appendix~\ref{app:xgb-samples}).

As shown in Table~\ref{tab:tabular-specialists}, \finjev{}, a single scorer trained across financial risk tasks, achieves higher macro ROC-AUC than all three tabular baselines. \finjev{} improves macro ROC-AUC by 2.98 percentage points over XGBoost, 2.05 over LightGBM, and 2.04 over TabPFN v2. Against TabPFN v2, the strongest tabular baseline by macro ROC-AUC, \finjev{} leads on 20 of the 30 tasks (Figure~\ref{fig:tabpfn-task-deltas}). Figures~\ref{fig:xgboost-task-deltas} and~\ref{fig:lightgbm-task-deltas} in Appendix~\ref{app:xgb-samples} show the corresponding task-level differences against XGBoost and LightGBM.

\subsection{Multi-task vs. single-task fine-tuning}
\label{sec:single-task-comparison}

\begin{table}[!htb]
\centering
\footnotesize
\caption{\textbf{Multi-task and single-task fine-tuning.} Scores are macro averages over the 30 binary tasks.}
\label{tab:single-task-comparison}
\setlength{\tabcolsep}{2pt}
\begin{tabular*}{\columnwidth}{@{\extracolsep{\fill}}lrrr@{}}
\toprule
Model & AUC $\uparrow$ & R@5\% $\uparrow$ & R@10\% $\uparrow$\\
\midrule
\finjev{} (9B) & \textbf{0.7805} & \textbf{26.33\%} & \textbf{38.49\%}\\
Single-task LoRA (9B) & 0.7582 & 20.99\% & 31.29\%\\
\bottomrule
\end{tabular*}
\end{table}

To assess the contribution of joint training, we compare \finjev{} with single-task adapters trained from the same backbone. For each of the 30 binary tasks, we fine-tune a separate Clef-Flash (9B) LoRA adapter with the same loss settings, using that task's cases from the three \finjev{}-SFT training epochs. As shown in Table~\ref{tab:single-task-comparison}, joint fine-tuning raises macro ROC-AUC by 2.23 percentage points and recall at a 10\% review budget by 7.19 points. Appendix~\ref{app:single-task-results} shows the per-task ROC-AUC differences.

\subsection{Out-of-distribution evaluation}
\label{sec:ood-evaluation}

We next examine whether \finjev{}'s gains in review recall generalize to unseen data sources for motor insurance claim prediction and card fraud detection. A key challenge in cross-source generalization is that different datasets may represent the same financial information through different features. For example, the Belgian motor portfolio records engine power in kilowatts, while the French portfolio reports a power class. Such feature mismatches prevent direct transfer of trained XGBoost and LightGBM models in a zero-shot setting. \finjev{}, however, can interpret the available fields as structured text and estimate the probability of the specified event without additional training.

We evaluate \finjev{}, Clef-Flash, and Qwen3.5 on two held-out data sources. The French motor third-party liability (TPL) task asks whether a policy incurs a claim within one year \citep{frenchmtpl}. CardSim tests fraud detection on card transactions generated from a model informed by empirical US payment statistics \citep{allen2025cardsim}.

\begin{table}[!htb]
\centering
\footnotesize
\caption{\textbf{Recall on two held-out sources.} R@5\% and R@10\% denote recall at review budgets of 5\% and 10\% for each source.}
\label{tab:ood}
\setlength{\tabcolsep}{2pt}
\begin{tabular*}{\columnwidth}{@{\extracolsep{\fill}}lrrrr@{}}
\toprule
 & \multicolumn{2}{c}{French TPL} & \multicolumn{2}{c}{CardSim}\\
\cmidrule(lr){2-3} \cmidrule(l){4-5}
Model & R@5\% & R@10\% & R@5\% & R@10\%\\
\midrule
\finjev{}-SFT (9B) & \textbf{8.33\%} & 15.91\% & 34.00\% & 43.00\%\\
\finjev{}-GRPO (9B) & \textbf{8.33\%} & \textbf{16.67\%} & \textbf{37.00\%} & \textbf{52.00\%}\\
Clef-Flash (9B) & 6.82\% & 12.12\% & 20.00\% & 32.00\%\\
Qwen3.5 (9B) & 6.30\% & 11.37\% & 15.65\% & 22.26\%\\
\bottomrule
\end{tabular*}
\end{table}

\finjev{}-SFT improves recall over Clef-Flash at both review budgets on the two held-out sources (Table~\ref{tab:ood}), suggesting that financial risk knowledge acquired during multi-task fine-tuning can transfer across data sources. At a 10\% budget, recall increases from 32.00\% to 43.00\% on CardSim and from 12.12\% to 15.91\% on the French motor portfolio.

\subsection{Effect of budget-aware GRPO}
\label{sec:budget-results}

We finally examine the effectiveness of \finjev{}-GRPO. We compare it with \finjev{}-SFT on the 30 binary tasks in the main test set. To give each task similar training exposure, we allocate nearly equal numbers of review queues to each task and draw the cases in each queue from a single source.

\begin{table}[!htb]
\centering
\caption{\textbf{Effect of Budget-Aware GRPO on \finjev{}.} Recall is averaged over the 30 binary tasks in the main test set.}
\label{tab:budget-rl}
\footnotesize
\setlength{\tabcolsep}{1.5pt}
\begin{tabular*}{\columnwidth}{@{\extracolsep{\fill}}lrrr@{}}
\toprule
Model (9B) & AUC & R@5\% & R@10\%\\
\midrule
\finjev{}-SFT & 0.7805 & 26.33\% & 38.49\%\\
\finjev{}-GRPO & \textbf{0.7831} & \textbf{26.86\%} & \textbf{39.10\%}\\
\bottomrule
\end{tabular*}
\end{table}

As shown in Table~\ref{tab:budget-rl}, budget-aware GRPO improves R@5\% from 26.33\% to 26.86\% and R@10\% from 38.49\% to 39.10\%. Meanwhile, macro ROC-AUC also improves from 0.7805 to 0.7831. These results suggest that budget-aware post-training can help prioritize positive cases under limited review budgets while preserving overall ranking performance. Appendix~\ref{app:budget-training} describes the training setup, and Appendix~\ref{app:budget-comparison} reports ablations of reward design, queue sampling, queue size, and the number of rollouts.

\section{Related Work}
\label{sec:related}

Jev, a System One model, scores candidate answers in one pass \citep{almeida2026jev}. Clef-Flash, Clef, Jev-Omni, Perplexity Decider, and WeMM-JEV implement general-purpose candidate scoring \citep{cloudflare2026clef,jevomni,perplexity2026deciderv12,wemmjev}. Google's Gemini Decision 2 and OpenAI's GPT-6 Luna also score options through their Decisions APIs \citep{yu2026geminidecision,openai2026decisions}. LightDecision-1 applies this approach to multimodal tasks \citep{shen2026lightdecision}, and MedJev applies it to medical images \citep{zhang2026medjev}. In finance, JevRisk combines predefined risk indicators with a general-purpose decision model for zero-shot risk assessment \citep{yang2026jevrisk}. \finjev{} specializes a System One model for financial risk scoring through multi-task SFT and budget-aware GRPO.

Financial risk evaluation must assess both probability estimates and risk rankings. MMDM evaluates answer selection and probability distributions across general decision tasks \citep{shen2026mmdm}. FinBen uses F1 and MCC to evaluate financial risk classification \citep{xie2024finben}. These metrics alone do not show whether predicted probabilities match observed event rates \citep{gneiting2007strictly,guo2017calibration} or how many positive cases analysts can identify within a fixed review budget. \jfb{} therefore evaluates ranking, probability quality, and review recall.

\section{Conclusion}

In this work, we build a System One language decision model for multi-task financial risk scoring. First, we construct \jfb{}, a benchmark covering 31 in-domain financial risk tasks with 47,264 test questions, along with two held-out data sources. Second, we train \finjev{} with multi-task SFT for binary and ordered outcomes, then introduce budget-aware GRPO to prioritize cases for review. Third, experiments show that \finjev{} improves in-domain ranking and probability quality, outperforms task-specific XGBoost by 2.98 percentage points in macro ROC-AUC, and raises recall on both held-out sources. At a 10\% review budget, GRPO updates further increase macro recall on the main test set. These findings suggest that multi-task SFT and budget-aware post-training serve complementary roles. 

Future work will pursue three directions. First, we will collaborate with banks and regulatory authorities to validate \finjev{} in operational risk screening. Second, we will incorporate more financial risk tasks and stronger foundation models to further improve risk scoring. Third, we will explore hybrid systems that combine risk indicators with LLM-based agents for autonomous financial risk auditing.

\section*{AI Disclosure Statement}

We used OpenAI Codex to assist with literature review, method and experiment design, data processing, code implementation, result analysis, figure preparation, and manuscript drafting. We verified the AI-assisted outputs against primary sources, experimental records, and independently recomputed metrics.

\section*{Impact Statement}

Our benchmark supports transparent evaluation of financial risk scoring by measuring both ranking and probability quality on the same cases. Potential harms include overconfidence under population shift, unequal errors across affected groups, and misuse of aggregate scores to justify individual decisions. Deployment requires independent validation, subgroup and prevalence checks, and human oversight.

\bibliography{references}

@inproceedings{xie2024finben,
  title     = {{FinBen}: A Holistic Financial Benchmark for Large Language Models},
  author    = {Xie, Qianqian and Han, Weiguang and Chen, Zhengyu and Xiang, Ruoyu and Zhang, Xiao and He, Yueru and others},
  booktitle = {Advances in Neural Information Processing Systems},
  volume    = {37},
  year      = {2024},
}

@inproceedings{zhao2024layer,
  title     = {Layer by Layer: Uncovering Where Multi-Task Learning Happens in Instruction-Tuned Large Language Models},
  author    = {Zhao, Zheng and Ziser, Yftah and Cohen, Shay B.},
  booktitle = {Proceedings of the 2024 Conference on Empirical Methods in Natural Language Processing},
  pages     = {15195--15214},
  year      = {2024},
  doi       = {10.18653/v1/2024.emnlp-main.847},
}

@inproceedings{wei2022finetuned,
  title     = {Finetuned Language Models Are Zero-Shot Learners},
  author    = {Wei, Jason and Bosma, Maarten and Zhao, Vincent Y. and Guu, Kelvin and Yu, Adams Wei and Lester, Brian and Du, Nan and Dai, Andrew M. and Le, Quoc V.},
  booktitle = {International Conference on Learning Representations},
  year      = {2022},
}

@inproceedings{xie2023pixiu,
  title     = {{PIXIU}: A Comprehensive Benchmark, Instruction Dataset and Large Language Model for Finance},
  author    = {Xie, Qianqian and Han, Weiguang and Zhang, Xiao and Lai, Yanzhao and Peng, Min and Lopez-Lira, Alejandro and Huang, Jimin},
  booktitle = {Advances in Neural Information Processing Systems},
  volume    = {36},
  year      = {2023},
  doi       = {10.52202/075280-1454}
}

@article{feng2024calm,
  title   = {Empowering Many, Biasing a Few: Generalist Credit Scoring through Large Language Models},
  author  = {Feng, Duanyu and Dai, Yongfu and Huang, Jimin and Zhang, Yifang and Xie, Qianqian and Han, Weiguang and Chen, Zhengyu and Lopez-Lira, Alejandro and Wang, Hao},
  journal = {arXiv preprint arXiv:2310.00566},
  year    = {2024},
}

@article{yang2026jevrisk,
  title   = {{JevRisk}: Zero-Shot Financial Risk Assessment with a Language Decision Model},
  author  = {Yang, Yaodong and Huang, Li and Liang, Junpeng and Ma, Yi and Tang, Hongyao and Fan, Xingyu and Li, Jinpeng and Liu, Furui},
  journal = {arXiv preprint arXiv:2611.26999},
  year    = {2026},
}

@article{wu2026creditr1,
  title   = {{CreditR1}: Calibration-Aware Reinforcement Learning for Interpretable Corporate Credit Risk Assessment with Large Language Models},
  author  = {Wu, Yuxuan and Dai, Haowen and Zhang, Yiheng and Ma, Jinping},
  journal = {Mathematics},
  volume  = {14},
  number  = {15},
  pages   = {2702},
  year    = {2026},
  doi     = {10.3390/math14152702}
}

@article{lin2026creditcardfraud,
  title   = {Reinforcement Learning of Large Language Models for Interpretable Credit Card Fraud Detection},
  author  = {Lin, Cooper and Zhang, Yanting and Ran, Maohao and Xue, Wei and Fan, Hongwei and Xu, Yibo and Wan, Zhenglin and Han, Sirui and Guo, Yike and Song, Jun},
  journal = {arXiv preprint arXiv:2601.05578},
  year    = {2026},
}

@article{altman2023amlworld,
  title   = {Realistic Synthetic Financial Transactions for Anti-Money Laundering Models},
  author  = {Altman, Erik and Blanu{\v{s}}a, Jovan and von Niederh{\"a}usern, Luc and Egressy, B{\'e}ni and Anghel, Andreea and Atasu, Kubilay},
  journal = {arXiv preprint arXiv:2306.16424},
  year    = {2023},
}

@inproceedings{berka1999financial,
  title     = {Guide to the Financial Data Set},
  author    = {Berka, Petr},
  booktitle = {PKDD'99 Workshop Notes on Discovery Challenge},
  year      = {1999},
}

@misc{beyer2024bondora,
  title        = {{Bondora} {P2P} Loans, May 2024 Snapshot},
  author       = {Beyer, Marco},
  howpublished = {Kaggle data archive},
  year         = {2024},
}

@misc{openml2023gmsc,
  title        = {Give Me Some Credit},
  author       = {{OpenML}},
  howpublished = {Dataset 45577, archived from the Kaggle competition},
  year         = {2023},
}

@misc{udacityprosper,
  title        = {{Prosper} Loan Data},
  author       = {{Udacity}},
  howpublished = {Prosper Marketplace data archive},
  year         = {n.d.},
}

@misc{fanniemaeloans,
  title        = {Single-Family Loan Performance Data},
  author       = {{Fannie Mae}},
  howpublished = {Historical mortgage performance dataset},
  year         = {2022},
}

@misc{openml2023heloc,
  title        = {{FICO HELOC} Cleaned},
  author       = {{OpenML}},
  howpublished = {Dataset 45553, from the FICO Explainable Machine Learning Challenge},
  year         = {2023},
}

@misc{openml2022hmeq,
  title        = {{HMEQ} Data},
  author       = {{OpenML}},
  howpublished = {Dataset 43320},
  year         = {2022},
}

@misc{adeodato2010pakdd,
  title        = {{PAKDD} 2010 Data Mining Competition},
  author       = {Adeodato, Paulo J. L. and Arnaud, Adrian L.},
  howpublished = {NeuroTech and the Federal University of Pernambuco},
  year         = {2010},
}

@misc{openml2024ltvehicle,
  title        = {{LT} Vehicle Loan Default Prediction},
  author       = {{OpenML}},
  howpublished = {Dataset 46430, archived from the Kaggle release},
  year         = {2024},
}

@article{li2018sbaloans,
  title   = {Should This Loan be Approved or Denied? A Large Dataset with Class Assignment Guidelines},
  author  = {Li, Min and Mickel, Amy and Taylor, Stanley},
  journal = {Journal of Statistics Education},
  volume  = {26},
  number  = {1},
  pages   = {55--66},
  year    = {2018},
  doi     = {10.1080/10691898.2018.1434342},
}

@misc{sbafoia,
  title        = {7(a) and 504 {FOIA} Loan Data},
  author       = {{U.S. Small Business Administration}},
  howpublished = {SBA Open Data},
  year         = {n.d.},
}

@misc{tomczak2016polish,
  title        = {Polish Companies Bankruptcy},
  author       = {Tomczak, Sebastian},
  howpublished = {UCI Machine Learning Repository},
  year         = {2016},
  doi          = {10.24432/C5F600},
}

@article{lombardo2022bankruptcy,
  title   = {Machine Learning for Bankruptcy Prediction in the American Stock Market: Dataset and Benchmarks},
  author  = {Lombardo, Gianfranco and Pellegrino, Mattia and Adosoglou, George and Cagnoni, Stefano and Pardalos, Panos M. and Poggi, Agostino},
  journal = {Future Internet},
  volume  = {14},
  number  = {8},
  pages   = {244},
  year    = {2022},
  doi     = {10.3390/fi14080244},
}

@misc{openml2022ratings,
  title        = {Corporate Credit Rating},
  author       = {{OpenML}},
  howpublished = {Dataset 43323},
  year         = {2022},
}

@misc{quinlan1987australian,
  title        = {Statlog (Australian Credit Approval)},
  author       = {Quinlan, Ross},
  howpublished = {UCI Machine Learning Repository},
  year         = {1987},
  doi          = {10.24432/C59012},
}

@misc{hofmann1994german,
  title        = {Statlog (German Credit Data)},
  author       = {Hofmann, Hans},
  howpublished = {UCI Machine Learning Repository},
  year         = {1994},
  doi          = {10.24432/C5NC77},
}

@misc{lendingclubdata,
  title        = {All {Lending Club} Loan Data},
  author       = {{Lending Club}},
  howpublished = {Kaggle data archive},
  year         = {n.d.},
}

@misc{ulbccf,
  title        = {Credit Card Fraud Detection},
  author       = {{ULB Machine Learning Group}},
  howpublished = {Kaggle dataset, Universit{\'e} Libre de Bruxelles},
  year         = {n.d.},
}

@inproceedings{kamaruddin2016ccfraud,
  title     = {Credit Card Fraud Detection Using Big Data Analytics: Use of {PSOAANN} Based One-Class Classification},
  author    = {Kamaruddin, Sk. and Ravi, Vadlamani},
  booktitle = {Proceedings of the International Conference on Informatics and Analytics},
  year      = {2016},
  doi       = {10.1145/2980258.2980319},
}

@misc{uci2020taiwan,
  title        = {Taiwanese Bankruptcy Prediction},
  author       = {{UCI}},
  howpublished = {UCI Machine Learning Repository, dataset from the Taiwan Economic Journal},
  year         = {2020},
  doi          = {10.24432/C5004D},
}

@misc{portoseguro2017,
  title        = {{Porto Seguro}'s Safe Driver Prediction},
  author       = {{Porto Seguro}},
  howpublished = {Kaggle competition dataset},
  year         = {2017},
}

@misc{travelinsurancedata,
  title        = {Travel Insurance},
  author       = {{mhdzahier}},
  howpublished = {Kaggle data archive},
  year         = {n.d.},
}

@article{zhang2026medjev,
  title   = {{MedJev}: A System One Vision-Language Decision Model for Fast and Effective Medical Image Understanding},
  author  = {Zhang, Fan and Wu, Hao and Wu, Jinyang and Qu, Hongyu and Lian, Zheng and Yin, Dongfu and Wen, Qingsong and Heng, Pheng-Ann},
  journal = {arXiv preprint arXiv:2611.20992},
  year    = {2026},
}

@article{shen2026mmdm,
  title   = {{MMDM}: Measuring Massive Multitask Decision Making},
  author  = {Shen, Junhao and Zong, Qing and Guo, Yue and Zhang, Zhanqiu and Guo, Yiwen and Cheng, Hong},
  journal = {arXiv preprint arXiv:2611.14309},
  year    = {2026},
}

@article{shen2026lightdecision,
  title   = {{LightDecision-1}: An Open-Vocabulary Probabilistic Multimodal Decision Model},
  author  = {Shen, Junhao and Gao, Mingqi and Xu, Zishan and Du, Enjun and Chen, Zirong and Li, Xinye and Huang, Jinyang and Zhang, Zhanqiu and Guo, Yiwen and Cheng, Hong},
  journal = {arXiv preprint arXiv:2611.37375},
  year    = {2026},
}

@misc{almeida2026jev,
  title        = {Introducing System One Models and {Jev}},
  author       = {Almeida, Diogo},
  howpublished = {TypeSafe AI},
  year         = {2026},
}

@misc{typesafeworkflow,
  title        = {Workflow Evals},
  author       = {{TypeSafe AI}},
  year         = {2026},
  note         = {Accessed November 28, 2026}
}

@misc{cloudflare2026clef,
  title        = {Introducing {Clef}: Our Open-Source Decision Models, and New {RL} Fine-Tuning Platform},
  author       = {Chen, Michelle and Reneau, Alex and Flansburg, Kevin},
  howpublished = {Cloudflare},
  year         = {2026},
}

@misc{perplexity2026deciderv12,
  title        = {{Perplexity Decider v1.2} Model Card},
  author       = {{Perplexity}},
  howpublished = {Hugging Face},
  year         = {2026},
  note         = {Repository \texttt{perplexity-ai/pplx-decider-v1.2}, revision \texttt{cce0f3f}},
}

@misc{wemmjev,
  title        = {{WeMM-JEV} Model Card},
  author       = {{Rover00}},
  howpublished = {Hugging Face},
  year         = {2026},
  note         = {Repository \texttt{Rover00/WeMM-JEV}, revision \texttt{a463f84}},
}

@misc{jevomni,
  title        = {{Jev-Omni} Model Card},
  author       = {{akhilaaa3}},
  howpublished = {Hugging Face},
  year         = {2026},
}

@misc{qwen35,
  title        = {{Qwen3.5-9B} Model Card},
  author       = {{Qwen Team}},
  howpublished = {Hugging Face},
  year         = {2026},
}

@inproceedings{hu2022lora,
  title     = {{LoRA}: Low-Rank Adaptation of Large Language Models},
  author    = {Hu, Edward J. and Shen, Yelong and Wallis, Phillip and Allen-Zhu, Zeyuan and Li, Yuanzhi and Wang, Shean and Wang, Lu and Chen, Weizhu},
  booktitle = {International Conference on Learning Representations},
  year      = {2022},
}

@inproceedings{guo2017calibration,
  title     = {On Calibration of Modern Neural Networks},
  author    = {Guo, Chuan and Pleiss, Geoff and Sun, Yu and Weinberger, Kilian Q.},
  booktitle = {International Conference on Machine Learning},
  pages     = {1321--1330},
  year      = {2017},
}

@article{gneiting2007strictly,
  title   = {Strictly Proper Scoring Rules, Prediction, and Estimation},
  author  = {Gneiting, Tilmann and Raftery, Adrian E.},
  journal = {Journal of the American Statistical Association},
  volume  = {102},
  number  = {477},
  pages   = {359--378},
  year    = {2007},
  doi     = {10.1198/016214506000001437}
}

@article{heitjan1991coarse,
  title   = {Ignorability and Coarse Data},
  author  = {Heitjan, Daniel F. and Rubin, Donald B.},
  journal = {The Annals of Statistics},
  volume  = {19},
  number  = {4},
  pages   = {2244--2253},
  year    = {1991},
  doi     = {10.1214/aos/1176348396}
}

@techreport{bcbs2005validation,
  title       = {Studies on the Validation of Internal Rating Systems},
  author      = {{Basel Committee on Banking Supervision}},
  institution = {Bank for International Settlements},
  type        = {Working Paper},
  number      = {14},
  year        = {2005},
}

@misc{bcbs2022irb,
  title        = {{CRE36}: {IRB} Approach---Minimum Requirements to Use {IRB} Approach},
  author       = {{Basel Committee on Banking Supervision}},
  howpublished = {Basel Framework},
  year         = {2022},
  note         = {Section 8, paragraph 36.123, version effective January 2023},
}

@misc{bcbs2025creditrisk,
  author = {{Basel Committee on Banking Supervision}},
  title = {Principles for the Management of Credit Risk},
  year = {2025},
}

@misc{bcbs2020operational,
  author = {{Basel Committee on Banking Supervision}},
  title = {Basel Framework: Operational Risk Standardised Approach},
  year = {2020},
}

@misc{iais2024icp,
  author = {{International Association of Insurance Supervisors}},
  title = {Insurance Core Principles and Common Framework},
  year = {2024},
}

@misc{fatf2019virtualassets,
  author = {{Financial Action Task Force}},
  title = {Guidance for a Risk-Based Approach to Virtual Assets and Virtual Asset Service Providers},
  year = {2019},
}

@misc{ukpayments2025,
  author = {{UK Department for Business and Trade}},
  title = {Reporting on Payment Practices and Performance},
  year = {2025},
}

@misc{fdicbankfailures,
  author = {{Federal Deposit Insurance Corporation}},
  title = {BankFind Suite Data and Failed Bank List},
  year = {n.d.},
}

@misc{casdatasetsmtpl,
  author = {Dutang, Christophe and Charpentier, Arthur},
  title = {{CASdatasets}: Actuarial Data Sets for Insurance},
  year = {n.d.},
}

@misc{haringamtpl,
  author = {Haringa, Martin},
  title = {Motor Third-Party Liability Insurance Data},
  year = {n.d.},
}

@inproceedings{jesus2022turning,
  author = {Jesus, S{\'e}rgio and Pombal, Jose and Alves, Duarte and others},
  title = {Turning the Tables: Biased, Imbalanced, Dynamic Tabular Datasets for {ML} Evaluation},
  booktitle = {Advances in Neural Information Processing Systems},
  year = {2022},
}

@misc{guillen2021insurance,
  author = {Guillen, Montserrat and Bolanc{\'e}, Catalina and Frees, Edward W. and Valdez, Emiliano A.},
  title = {Insurance Data for Homeowners and Motor Insurance Customers Monitored over Five Years},
  year = {2021},
}

@misc{casdatasetshealth,
  author = {Dutang, Christophe and Charpentier, Arthur},
  title = {European Health Insurance},
  year = {n.d.},
}

@misc{vesta2019fraud,
  author = {{IEEE Computational Intelligence Society} and {Vesta}},
  title = {{IEEE-CIS} Fraud Detection},
  year = {2019},
}

@misc{bansalcarclaims,
  author = {Bansal, Shivam},
  title = {Vehicle Insurance Claim Fraud Detection},
  year = {n.d.},
}

@misc{homecredit2024stability,
  author = {{Home Credit}},
  title = {Credit Risk Model Stability},
  year = {2024},
}

@techreport{allen2025cardsim,
  author      = {Allen, Jeffrey S.},
  title       = {{CardSim}: A Bayesian Simulator for Payment Card Fraud Detection Research},
  institution = {Board of Governors of the Federal Reserve System},
  type        = {Finance and Economics Discussion Series},
  number      = {2025-017},
  year        = {2025},
  doi         = {10.17016/FEDS.2025.017},
}

@misc{frenchmtpl,
  author = {{OpenML}},
  title = {{freMTPL2freq}: French Motor Third-Party Liability Frequency},
  year = {2018},
}

@article{bahnsen2016fraudfeatures,
  author  = {Correa Bahnsen, Alejandro and Aouada, Djamila and Stojanovic, Aleksandar and Ottersten, Bj{"o}rn},
  title   = {Feature Engineering Strategies for Credit Card Fraud Detection},
  journal = {Expert Systems with Applications},
  volume  = {51},
  pages   = {134--142},
  year    = {2016},
  doi     = {10.1016/j.eswa.2015.12.030},
}

@article{bussmann2021creditrisk,
  author  = {Bussmann, Niklas and Giudici, Paolo and Marinelli, Dimitri and Papenbrock, Jochen},
  title   = {Explainable Machine Learning in Credit Risk Management},
  journal = {Computational Economics},
  volume  = {57},
  number  = {1},
  pages   = {203--216},
  year    = {2021},
  doi     = {10.1007/s10614-020-10042-0},
}

@inproceedings{chen2016xgboost,
  author = {Chen, Tianqi and Guestrin, Carlos},
  title = {{XGBoost}: A Scalable Tree Boosting System},
  booktitle = {Proceedings of the 22nd ACM SIGKDD International Conference on Knowledge Discovery and Data Mining},
  year = {2016},
  doi = {10.1145/2939672.2939785}
}

@inproceedings{wang2020smallbusiness,
  author = {Wang, Wei and Lesner, Christopher and Ran, Alexander and Rukonic, Marko and Xue, Jason and Shiu, Eric},
  title = {Using Small Business Banking Data for Explainable Credit Risk Scoring},
  booktitle = {Proceedings of the AAAI Conference on Artificial Intelligence},
  year = {2020},
}

@inproceedings{ke2017lightgbm,
  author = {Ke, Guolin and Meng, Qi and Finley, Thomas and Wang, Taifeng and Chen, Wei and Ma, Weidong and Ye, Qiwei and Liu, Tie-Yan},
  title = {{LightGBM}: A Highly Efficient Gradient Boosting Decision Tree},
  booktitle = {Advances in Neural Information Processing Systems},
  volume = {30},
  year = {2017},
}

@article{hollmann2025tabpfn,
  author = {Hollmann, Noah and M{\"u}ller, Samuel and Purucker, Lennart and Krishnakumar, Arjun and K{\"o}rfer, Max and Hoo, Shi Bin and Schirrmeister, Robin Tibor and Hutter, Frank},
  title = {Accurate Predictions on Small Data with a Tabular Foundation Model},
  journal = {Nature},
  volume = {637},
  number = {8045},
  pages = {319--326},
  year = {2025},
  doi = {10.1038/s41586-024-08328-6},
}

@article{shao2024deepseekmath,
  author = {Shao, Zhihong and Wang, Peiyi and Zhu, Qihao and Xu, Runxin and Song, Junxiao and Bi, Xiao and Zhang, Haowei and Zhang, Mingchuan and Li, Y. K. and Wu, Y. and Guo, Daya},
  title = {{DeepSeekMath}: Pushing the Limits of Mathematical Reasoning in Open Language Models},
  journal = {arXiv preprint arXiv:2402.03300},
  year = {2024}
}

@article{schulman2017ppo,
  author = {Schulman, John and Wolski, Filip and Dhariwal, Prafulla and Radford, Alec and Klimov, Oleg},
  title = {Proximal Policy Optimization Algorithms},
  journal = {arXiv preprint arXiv:1707.06347},
  year = {2017}
}

@inproceedings{oosterhuis2021ranking,
  author = {Oosterhuis, Harrie},
  title = {Computationally Efficient Optimization of {Plackett--Luce} Ranking Models for Relevance and Fairness},
  booktitle = {Proceedings of the 44th International ACM SIGIR Conference on Research and Development in Information Retrieval},
  year = {2021}
}

@misc{yu2026geminidecision,
  author = {Yu, Felix and McCarthy, Sarah},
  title = {{Gemini Decision 2}: A Frontier Decision Model},
  howpublished = {Google DeepMind, The Keyword},
  year = {2026},
  month = dec
}

@misc{openai2026decisions,
  author = {{OpenAI}},
  title = {Build More Responsive Apps with the {Decisions API}},
  howpublished = {OpenAI},
  year = {2026},
  month = oct
}
\bibliographystyle{icml2027}

\endgroup
\onecolumn
\appendix

\begin{center}
\large\bfseries Appendix Contents of FinJev
\end{center}
\begingroup
\normalsize
\setlength{\parskip}{0pt}
\newcommand{\appendixentry}[2]{%
  \noindent\hyperref[#1]{Appendix~\ref*{#1}: #2}\dotfill\pageref{#1}\par\vspace{2pt}}
\appendixentry{app:construction}{JevFinBench Tasks and Risk Categories}
\appendixentry{app:sources}{Data Sources and Question Types}
\appendixentry{app:audit}{Data Splits and Overlap Controls}
\appendixentry{app:capped-test}{Test Sampling and Weights}
\appendixentry{app:resampling}{Metric Aggregation and Paired Bootstrap Intervals}
\appendixentry{app:sampling}{Hierarchical Training-Set Sampling}
\appendixentry{app:training}{Multi-Task SFT and Checkpoint Selection}
\appendixentry{app:budget-training}{Training with Budget-Aware GRPO}
\appendixentry{app:per-task}{Per-Task Results for Binary and Ordered Questions}
\appendixentry{app:categories}{Performance by Risk Category}
\appendixentry{app:xgb-samples}{Tabular Baselines and Per-Task Comparisons}
\appendixentry{app:single-task-results}{Multi-Task vs. Single-Task Fine-Tuning}
\appendixentry{app:loss-ablation}{Ablation of Supervised Loss Terms}
\appendixentry{app:budget-comparison}{Budget-Aware GRPO Experiments}
\appendixentry{app:qwen-finetuning}{Fine-Tuning Qwen3.5 (9B)}
\appendixentry{sec:limits}{Limitations}
\appendixentry{app:task-qa}{Per-Task Question and Answer Examples}
\endgroup

\section{JevFinBench Tasks and Risk Categories}
\label{app:construction}

\begin{figure}[H]
\centering
\includegraphics[width=.51\textwidth]{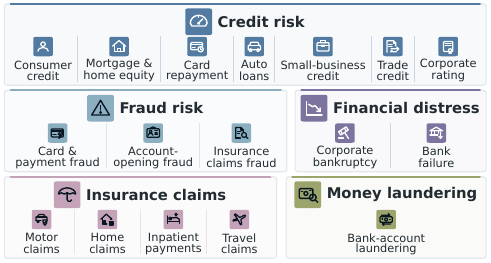}
\caption{\textbf{Financial risk taxonomy.} The 31 in-domain tasks span 17 subcategories in five risk categories.}
\label{fig:training-taxonomy}
\end{figure}

\jfb{} organizes 31 financial risk tasks into five categories and 17 subcategories according to their prediction targets (Figure~\ref{fig:training-taxonomy}, Table~\ref{tab:risktypes}). Credit risk concerns payment obligations, financial distress covers bankruptcies and bank failures, and fraud risk covers deception. Insurance tasks predict claims or payouts. Money laundering is a separate compliance category. We draw on Basel, IAIS, and FATF guidance \citep{fatf2019virtualassets,bcbs2020operational,iais2024icp,bcbs2025creditrisk}.

\begin{table}[H]
\centering
\small
\setlength{\tabcolsep}{3pt}
\renewcommand{\arraystretch}{0.85}
\caption{\textbf{Risk taxonomy of the capped in-domain test.} Numbers in parentheses give the task count within each subcategory.}
\label{tab:risktypes}
\begin{tabular*}{\columnwidth}{@{\extracolsep{\fill}}>{\raggedright\arraybackslash}p{.21\columnwidth}>{\raggedright\arraybackslash}p{.67\columnwidth}c@{}}
\toprule
Risk category & Test subcategories & Tasks\\
\midrule
Credit risk & Consumer credit (8), mortgage and home equity (3), card repayment (1), auto loans (1), small-business credit (1), trade credit (1), corporate rating (1) & 16\\
Fraud risk & Card and payment fraud (3), account-opening fraud (1), insurance claims fraud (1) & 5\\
Financial distress & Corporate bankruptcy (3), bank failure (1) & 4\\
Insurance claims & Motor claims (2), home claims (1), inpatient payments (1), travel claims (1) & 5\\
Money laundering & Bank-account laundering (1) & 1\\
\midrule
Total & 17 subcategories & 31\\
\bottomrule
\end{tabular*}
\end{table}

\section{Data Sources and Question Types}
\label{app:sources}

Table~\ref{tab:training-data} lists the sources and case counts for each task. We group the motor portfolios from Belgium and the Netherlands into one task. The two releases of Polish bankruptcy data (UCI and FinBen) also share a task, as do the Fannie Mae loan cohorts. Within each source, we group identical inputs and retain the counts of each outcome. We keep the published FinBen questions and labels.

A single loan can support both a binary default question and an ordered repayment severity question. Both questions belong to the same task. We supervise severity in 12 credit and bankruptcy tasks, ten of which have informative test labels. Including corporate credit rating (six grades, 298 test cases), \texttt{score} covers 13 training and 11 in-domain test tasks. Appendix~\ref{app:task-qa} gives examples and a complete model request.

\begin{table}[H]
\centering
\fontsize{7.5}{8.85}\selectfont
\setlength{\tabcolsep}{1.4pt}
\renewcommand{\arraystretch}{0.92}
\caption{\textbf{Training and held-out data sources.} The 32 source groups cover 31 training tasks. The motor portfolios from Belgium and the Netherlands share Task~16. For training sources, \emph{Cases} counts distinct examples sampled across three epochs. For held-out sources, it gives the full source population.}
\label{tab:training-data}
\resizebox{\textwidth}{!}{%
\begin{tabular}{@{}clllllc@{}}
\toprule
ID & Source group & Risk category & Subcategory & Target & Data source & Cases\\
\midrule
1 & Berka & Credit risk & Consumer credit & Unpaid loan or borrower in debt & Czech bank data (PKDD 1999) \citep{berka1999financial} & 328\\
2 & Bondora & Credit risk & Consumer credit & Loan 60+ days past due & Bondora loans 2009--2016 \citep{beyer2024bondora} & 13,100\\
3 & GMSC & Credit risk & Consumer credit & 90-day delinquency within 2 years & OpenML 45577 \citep{openml2023gmsc} & 16,924\\
4 & Prosper & Credit risk & Consumer credit & Loan default or charge-off & Prosper Marketplace \citep{udacityprosper} & 14,350\\
5 & Fannie Mae & Credit risk & Mortgage/home equity & 90+ days late or adverse exit (2 yr) & Fannie Mae loans 2000--2022 \citeyearpar{fanniemaeloans} & 50,418\\
6 & HELOC & Credit risk & Mortgage/home equity & 90+ days late in 2 yr of opening & FICO HELOC (OpenML 45553) \citep{openml2023heloc} & 8,890\\
7 & HMEQ & Credit risk & Mortgage/home equity & Home equity default or serious arrears & OpenML 43320 \citep{openml2022hmeq} & 5,376\\
8 & Brazil card & Credit risk & Card repayment & Card payment 60+ days late (1 yr) & PAKDD 2010 (Brazil) \citep{adeodato2010pakdd} & 37,298\\
9 & LT Vehicle & Credit risk & Auto loans & Vehicle loan default & L\&T Finance, OpenML 46430 \citep{openml2024ltvehicle} & 51,520\\
10 & SBA & Credit risk & Small-business credit & Small-business loan charge-off & SBA loans \citep{li2018sbaloans}, FOIA \citeyearpar{sbafoia} & 53,536\\
11 & Polish bankruptcy & Financial distress & Corporate bankruptcy & Corporate bankruptcy & UCI 5thYear, FinBen \texttt{en-polish} \citeyearpar{tomczak2016polish,xie2024finben} & 9,215\\
12 & US Bankruptcy & Financial distress & Corporate bankruptcy & Bankruptcy filing within 1 yr & U.S. public-company panel 1999--2018 \citeyearpar{lombardo2022bankruptcy} & 8,064\\
13 & AMLWorld & Money laundering & Account laundering & Account-level laundering & AMLWorld (synthetic) \citep{altman2023amlworld} & 29,464\\
14 & UK supplier pay. & Credit risk & Trade credit & At least 30\% of supplier payments late & UK payment practices reports \citeyearpar{ukpayments2025} & 4,240\\
15 & U.S. bank failure & Financial distress & Bank failure & FDIC closure within 12 mo. & FDIC BankFind, Failed Bank List \citeyearpar{fdicbankfailures} & 28,765\\
16 & Belgium motor TPL & Insurance claims & Motor claims & Any claim within 1 year & beMTPL97 \citep{casdatasetsmtpl} & 22,525\\
16 & Netherlands motor TPL & Insurance claims & Motor claims & Any claim within 1 year & MTPL \citep{haringamtpl} & 11,282\\
17 & Feedzai BAF & Fraud risk & Account-opening fraud & Account-opening fraud & Feedzai BAF (synthetic) \citep{jesus2022turning} & 58,412\\
18 & Spanish home & Insurance claims & Home claims & Claim cost $>0$ in policy year & Spanish insurance portfolio \citep{guillen2021insurance} & 6,913\\
19 & European health & Insurance claims & Inpatient payments & Inpatient payout $>0$ over 18 mo. & CASdatasets health portfolio \citeyearpar{casdatasetshealth} & 1,362\\
20 & IEEE-CIS & Fraud risk & Card/payment fraud & E-commerce payment fraud & IEEE-CIS and Vesta \citeyearpar{vesta2019fraud} & 20,772\\
21 & Vehicle claims & Fraud risk & Claims fraud & Motor claim flagged as fraud & Vehicle claim fraud dataset \citep{bansalcarclaims} & 692\\
22 & Home Credit & Credit risk & Consumer credit & Default in observation window & Home Credit Model Stability \citeyearpar{homecredit2024stability} & 17,670\\
23 & Australian & Credit risk & Consumer credit & Adverse credit classification & \texttt{en-australian} \citep{quinlan1987australian} & 482\\
24 & German & Credit risk & Consumer credit & Adverse credit classification & \texttt{en-german} \citep{hofmann1994german} & 640\\
25 & LendingClub & Credit risk & Consumer credit & Adverse loan status & \texttt{en-lendingclub} \citep{lendingclubdata} & 8,956\\
26 & CCF & Fraud risk & Card/payment fraud & Credit-card fraud & \texttt{en-ccf} \citeyearpar{ulbccf} & 7,935\\
27 & CCFraud & Fraud risk & Card/payment fraud & Fraudulent credit-card profile & \texttt{en-ccfraud} \citep{kamaruddin2016ccfraud} & 7,066\\
28 & Taiwan & Financial distress & Corporate bankruptcy & Corporate bankruptcy & \texttt{en-taiwan} \citep{uci2020taiwan} & 4,114\\
29 & Porto Seguro & Insurance claims & Motor claims & Motor insurance claim & \texttt{en-portoseguro} \citep{portoseguro2017} & 8,332\\
30 & TravelInsurance & Insurance claims & Travel claims & Travel insurance claim & \texttt{en-travelinsurance} \citep{travelinsurancedata} & 8,269\\
31 & Corporate Rating & Credit risk & Corporate rating & Six-grade agency rating & OpenML 43323 \citep{openml2022ratings} & 1,680\\
\midrule
\multicolumn{2}{@{}l}{\textbf{Training total}} & & & & & \textbf{518,590}\\
\midrule
\multicolumn{7}{c}{\textit{Held-out data sources}}\\
\cmidrule(lr){1-7}
O1 & French motor TPL & Insurance claims & Motor claims & Any claim within 1 year & freMTPL2freq \citep{frenchmtpl} & 167,607\\
O2 & CardSim & Fraud risk & Card and payment fraud & Payment flagged as fraud & CardSim payments (simulated) \citeyearpar{allen2025cardsim} & 177,283\\
\bottomrule
\end{tabular}%
}
\end{table}

\section{Data Splits and Overlap Controls}
\label{app:audit}

Nine FinBen tasks retain their published splits \citep{xie2024finben,feng2024calm}. When creating new splits, we group records with identical inputs to reduce the risk of information leakage across the training, validation, and test sets. Where entity identifiers are available, we also keep all records for each entity in the same set. For example, all records with the same Fannie Mae loan ID stay in one set. We test on Prosper loans originated after 2008 and Bondora loans originated after 2015.

\looseness=-1 We compare record IDs, case identities, and original features across releases of South German credit, Polish corporate bankruptcy, and Taiwanese corporate bankruptcy to identify duplicate records and shared cohorts. Of the 21,232 binary cases we audit, 124 match records in the published FinBen test sets, and 910 are distinct records drawn from source datasets also used in the FinBen test sets. We keep the FinBen version of test records and exclude all 1,034 cases from the test set of additional datasets. We verify that there is no record overlap between the training, validation, and test sets. We also correct the feature mapping in the Taiwan corporate bankruptcy dataset against the original table, retaining all 1,365 test IDs and labels.

We hold out the French motor portfolio and CardSim from training and validation (Appendix~\ref{app:held-out}).

\section{Test Sampling and Weights}
\label{app:capped-test}

\subsection{Main test set}

To control evaluation costs, we sample at most 2,000 test cases per task, yielding 39,914 cases across 31 tasks (Table~\ref{tab:capped-test}).

Estimating recall for rare events requires enough positive cases in the test sample. For each binary task above the cap, we sample according to the original label proportions, with a minimum of 100 positive cases when available. If the full test set contains fewer than 100 positive cases, we retain them all. We draw negative cases to bring the total to 2,000.

\begin{table}[H]
\centering
\caption{\textbf{Composition of the in-domain test by risk category.} Full and capped counts give the number of distinct test cases before and after the per-task cap.}
\label{tab:capped-test}
\small
\setlength{\tabcolsep}{3pt}
\begin{tabular*}{\columnwidth}{@{\extracolsep{\fill}}lrrr@{}}
\toprule
Risk category & Tasks & Full & Capped\\
\midrule
Credit risk & 16 & 328,277 & 12,300\\
Fraud risk & 5 & 223,157 & 10,000\\
Financial distress & 4 & 23,972 & 5,614\\
Insurance claims & 5 & 45,626 & 10,000\\
Money laundering & 1 & 2,048 & 2,000\\
\midrule
\textbf{Total} & \textbf{31} & \textbf{623,080} & \textbf{39,914}\\
\bottomrule
\end{tabular*}
\end{table}

We sample positive and negative cases separately within each source. A case is assigned to the positive sampling group if it contains at least one positive outcome. For example, if three policies with identical inputs form one case and one policy has a claim, we count it as one positive case for sampling and use all three outcomes for scoring.

For each label, we divide the sample among sources in proportion to their original case counts. After rounding, we sample uniformly without replacement within each group, drawing at least one case from every group represented in the full test set.

The motor liability claim prediction task has two sources, one from Belgium and one from the Netherlands. Its sample includes 229 positive and 1,771 negative cases. Belgium accounts for about 77\% of the original positives (1,657 of 2,153), so we draw 176 positive cases from Belgium and 53 from the Netherlands.

For each sampling group $h$ within a source, let $N_h$ be the number of cases before sampling and $n_h$ the number sampled. Each sampled case receives weight $N_h/n_h$, giving the group a total weight of $N_h$ and restoring its original share of the source. For example, each sampled positive case from Belgium receives a weight of $1{,}657/176\approx9.4$.

\subsection{Held-out test sets}
\label{app:held-out}

We sample 2,000 cases each from 167,607 French motor insurance records and 177,283 simulated CardSim payments for the evaluation in Section~\ref{sec:ood-evaluation} \citep{allen2025cardsim,frenchmtpl}. CardSim models transactions using US consumer payment diaries and Federal Reserve payment statistics. It labels roughly the top 1\% of its ranked payments as fraudulent. Model inputs include the amount, card type, channel, distance, and timing.

\section{Metric Aggregation and Paired Bootstrap Intervals}
\label{app:resampling}

For binary questions, we average the source scores within each task, then average the 30 task scores with equal weight (Section~\ref{sec:evaluation-protocol}). For ROC-AUC, a positive--negative pair with equal scores receives half credit. When several cases share the risk score at the review cutoff, we assign them fractional credit in proportion to the remaining review budget. The fraction equals the remaining budget divided by the total weight of the tied cases.

We use paired bootstrap resampling to estimate how sensitive performance differences between models are to the selection of test cases. For each source that contains both positive and negative outcomes, we group cases that share the same request. We resample groups with replacement within three strata (positive only, negative only, and mixed), preserving each stratum's size and each group's outcomes and sampling weights.

For each of 1,000 in-domain resamples, we compute source-level ROC-AUC for both models on the same cases. We average across sources within each task, then across tasks overall and within each category. We form the 95\% interval by taking the 2.5th and 97.5th percentiles of the resulting scores or differences.

For each held-out source, we recompute R@5\% and R@10\% on 2,000 paired bootstrap samples drawn in the same way.

\section{Hierarchical Training-Set Sampling}
\label{app:sampling}

\begin{figure}[H]
\centering
\includegraphics[width=\textwidth]{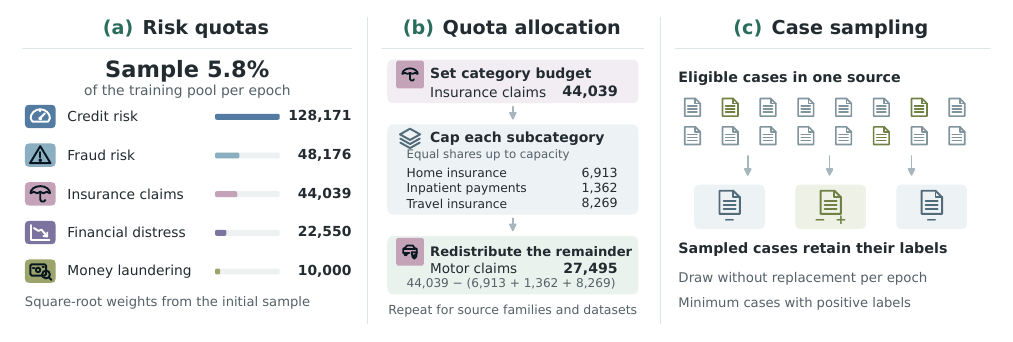}
\caption{\textbf{Hierarchical sampling for financial risk training.} (a) Bars show the per-epoch quotas obtained by weighting each category by the square root of its share in the initial sample. The total quota is 252,936 of the 4,378,127 eligible training cases (5.8\%). (b) Each risk category sets a total budget. Subcategories receive equal shares up to their available capacity. In the example, home insurance, inpatient payments, and travel insurance reach their caps, and the remaining quota goes to motor claims. The same rule applies to source families and datasets. (c) After allocation, we draw cases from the eligible pool without replacement within each epoch. A case represents one model input and can carry several observed outcomes if their inputs match. Olive marks cases with a positive outcome, for which the sampler sets a minimum count.}
\label{fig:hierarchical-sampling}
\end{figure}

The 4,378,127 eligible training cases are unevenly distributed across risk categories. We use hierarchical sampling to reduce training costs while maintaining coverage of less frequent tasks. We sample 252,936 cases per epoch (5.8\% of the pool). Across the three epochs, the samples cover 518,590 distinct training cases. Figure~\ref{fig:hierarchical-sampling} illustrates the three sampling steps and reports the final counts by risk category.

\begin{itemize}
\item \textbf{Step 1. Build the initial sample.} We draw cases from the training pool, with a default limit of 20,000 cases per source family per epoch. Because AMLWorld consists entirely of simulated transactions, we limit it to 10,000 cases per epoch. Families without a limit contribute all eligible cases. To keep rare outcomes represented in capped binary datasets, we draw positive and negative cases at random from separate groups. We draw roughly equal numbers from each group when both have enough cases. If either group contains too few cases to fill half the allocation, we retain all its cases and sample at most three times as many cases from the other group, subject to the original allocation.
\item \textbf{Step 2. Set the number of cases per category.} For each risk category, we compute its sampling weight as the square root of its proportion in the initial sample from Step~1. We then allocate the per-epoch training budget in proportion to these weights. If a category cannot fill its share, we redistribute the unused budget among categories with more cases available, using the same weights. For example, these weights initially allocate about 27,420 cases to money laundering. AMLWorld is the only training task in this category, and it has a limit of 10,000 cases per epoch. We therefore redistribute the unused allocation of about 17,420 cases among the other categories in proportion to their weights.
\item \textbf{Step 3. Draw the training cases.} Within each risk category, we distribute its allocated number of training cases across three hierarchical levels (subcategories, source families, and datasets). At each level, we give the groups equal shares up to the number of cases available. We draw cases from each dataset without replacement and preserve a minimum number of positive cases where available.
\end{itemize}

Table~\ref{tab:training-sampled-counts} gives the initial and final sample sizes for every training task. In the reported run, the final draw for HMEQ was capped at 5,000 cases per epoch.

\begin{table}[htbp]
\centering
\small
\caption{\textbf{Training cases sampled per task and epoch.} Initial counts are used to set the category weights. Final counts give the cases used for training. Where counts vary, the three values correspond to epochs 1, 2, and 3. Task IDs follow Table~\ref{tab:training-data}.}
\label{tab:training-sampled-counts}
\setlength{\tabcolsep}{3pt}
\renewcommand{\arraystretch}{0.90}
\begin{tabular*}{\linewidth}{@{\extracolsep{\fill}}clrr@{\hspace{1.8em}}clrr@{}}
\toprule
ID & Task & Initial & Final & ID & Task & Initial & Final\\
\cmidrule(r){1-4}\cmidrule(l){5-8}
1 & Berka & 328 & 328 & 17 & Feedzai BAF & 20,000 & 20,000\\
2 & Bondora & 20,000 & 5,935 & 18 & Spanish home & 484 & 6,913\\
3 & GMSC & 20,000 & 5,935 & 19 & European health & 12 & 1,362\\
4 & Prosper & 20,000 & 5,935 & 20 & IEEE-CIS & 4,532 & 12,483\\
5 & Fannie Mae & 20,000 & 17,236 & 21 & Vehicle claims & 316 & 692\\
6 & HELOC & 8,890 & 8,890 & 22 & Home Credit & 20,000 & 5,935\\
7 & HMEQ & 4,372 & 5,000 & 23 & Australian & 482 & 482\\
8 & Brazil card & 20,000 & 20,000 & 24 & German & 640 & 640\\
9 & LT Vehicle & 20,000 & 20,000 & 25 & LendingClub & 7,648 & 5,935\\
10 & SBA & 20,000 & 20,000 & 26 & CCF & 68 & 7,935\\
11 & Polish bankruptcy & 2,264 & 5,638 & 27 & CCFraud & 1,684 & 7,066\\
12 & US Bankruptcy & 1,892 & 2,818 / 2,819 / 2,819 & 28 & Taiwan & 524 & 2,819 / 2,818 / 2,818\\
13 & AMLWorld & 10,000 & 10,000 & 29 & Porto Seguro & 1,232 & 8,332\\
14 & UK supplier pay. & 4,240 & 4,240 & 30 & TravelInsurance & 500 & 8,269\\
15 & U.S. bank failure & 1,148 & 11,275 & 31 & Corporate Rating & 1,680 & 1,680\\
16 & Motor TPL & 20,000 & 19,163 & \multicolumn{2}{l}{\textbf{Total}} & \textbf{252,936} & \textbf{252,936}\\
\bottomrule
\end{tabular*}
\end{table}

\section{Multi-Task SFT and Checkpoint Selection}
\label{app:training}

\paragraph{Training configuration.}
We fine-tune for three epochs in BF16 on eight NVIDIA A40 GPUs, with a global batch size of 64 cases and a 4,096-token input limit. We use LoRA with rank 16, $\alpha=32$, and dropout 0.05. We use the AdamW optimizer with a peak learning rate of $10^{-4}$, a weight decay of 0.01, and a cosine learning rate schedule with linear warmup over the first 3\% of training steps.

\paragraph{Grouped and interval labels.}
For observations with the same model input, the observation-averaged Brier score is $(p-\bar y)^2+\bar y(1-\bar y)$. Equation~\ref{eq:brier-loss} drops the second term because it depends only on the observed event frequency $\bar y$ and is constant with respect to the model parameters.

We exclude ordered questions from $A(x)$ in Equation~\ref{eq:case-loss} when all their observed labels cover the full range of levels. These labels yield zero interval NLL and provide no exact level for RPS. Excluding these questions keeps them from reducing the weight of the other supervised questions in the same case.

\begin{figure}[htbp]
\centering
\includegraphics[width=.65\linewidth]{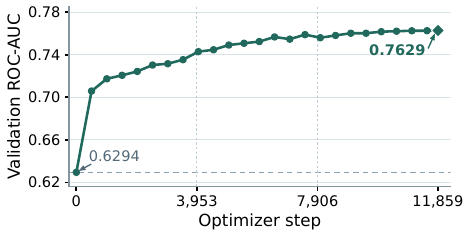}
\caption{\textbf{Checkpoint validation.} Each point gives macro ROC-AUC across the validation source families. Vertical lines mark epoch boundaries. The dashed horizontal line gives the frozen backbone score.}
\label{fig:validation-auc}
\end{figure}

\paragraph{Checkpoint selection.}
We select the checkpoint with the highest macro ROC-AUC across source families. The validation set contains 13,950 cases from source families with both positive and negative outcomes. We compute ROC-AUC separately for each family and average the scores with equal weight. We evaluate the frozen backbone before training, then evaluate the fine-tuned model every 500 optimizer steps and at the final step. The average ROC-AUC rises from 0.6294 for the backbone to 0.7059 after 500 steps. The final checkpoint at step 11,859 achieves the highest validation ROC-AUC of 0.7629 (Figure~\ref{fig:validation-auc}). We select this checkpoint as \finjev{}-SFT for evaluation and subsequent budget-aware GRPO.

\section{Training with Budget-Aware GRPO}
\label{app:budget-training}

\subsection{Initialization and training queues}
We initialize \finjev{}-GRPO from the selected \finjev{}-SFT checkpoint and update its LoRA adapter. A frozen copy of the checkpoint serves as the KL reference in Equation~\ref{eq:budget-total}.

We use task-balanced sampling to construct 250 review queues from the first SFT epoch. We assign eight queues to each of the 30 binary tasks and randomly select ten tasks to receive one additional queue each. Each queue contains up to 128 cases from a single source so that all cases share the same risk definition. A case may appear in different queues but only once within a queue. The 250 queues contain 31,589 case appearances from 29,429 distinct cases.

\subsection{Optimization schedule}
We train on four GPUs using AdamW with a peak learning rate of $5\times10^{-6}$ and weight decay of 0.01. We use a cosine learning rate schedule with linear warmup over the first 3\% of the full training schedule. We linearly decrease $\tau$ from 0.5 to 0.1 over 250 queues. We perform two optimizer updates per queue and report results after 500 updates to evaluate the effectiveness of short GRPO post-training. We optimize Equation~\ref{eq:budget-total} with no supervised loss during this stage.

\subsection{Ranking updates}
Algorithm~\ref{alg:budget-rl} uses the same rankings for both updates on a queue. Before optimization, we store the conditional probabilities of all sampled choices under the sampling policy. After the first update, we recompute these probabilities under the updated policy using the same sampled rankings. This gives the probability ratios used in Equation~\ref{eq:budget-grpo}. We draw new rankings when moving to the next queue. We set $A_g=0$ when the standard deviation of rewards in its group is below $10^{-6}$.

For efficient sampling, we add independent standard Gumbel noise to the temperature-scaled scores $s_i/\tau$ and sort the perturbed scores in descending order. We reuse the same risk scores for all 128 rankings, so sampling requires only one set of scores per queue. At test time, we sort the predicted probabilities directly.

\begin{algorithm}[H]
\normalsize
\caption{Budget-Aware GRPO for financial review}
\label{alg:budget-rl}
\begin{algorithmic}[1]
\REQUIRE Starting model $p_{\mathrm{ref}}$, training queues
\STATE Initialize $p_\theta$ from $p_{\mathrm{ref}}$ and freeze $p_{\mathrm{ref}}$.
\FOR{each training queue}
  \STATE Compute reference probabilities for all questions.
  \IF{the queue contains binary questions}
    \STATE Score the cases with the current model.
    \STATE Sample 128 rankings using Equation~\ref{eq:ranking-policy} and store the choice probabilities.
    \STATE Compute each ranking's reward using Equation~\ref{eq:budget-reward}.
    \STATE Form eight groups of 16 rankings and standardize rewards within each group to obtain $A_g$.
  \ENDIF
  \FOR{two updates}
    \STATE Recompute scores and evaluate Equation~\ref{eq:budget-grpo} using the stored rankings, or set the policy loss to zero for ordered-only queues.
    \STATE Update the LoRA parameters using Equation~\ref{eq:budget-total}.
  \ENDFOR
\ENDFOR
\end{algorithmic}
\end{algorithm}

\begin{figure}[H]
\centering
\includegraphics[width=\textwidth]{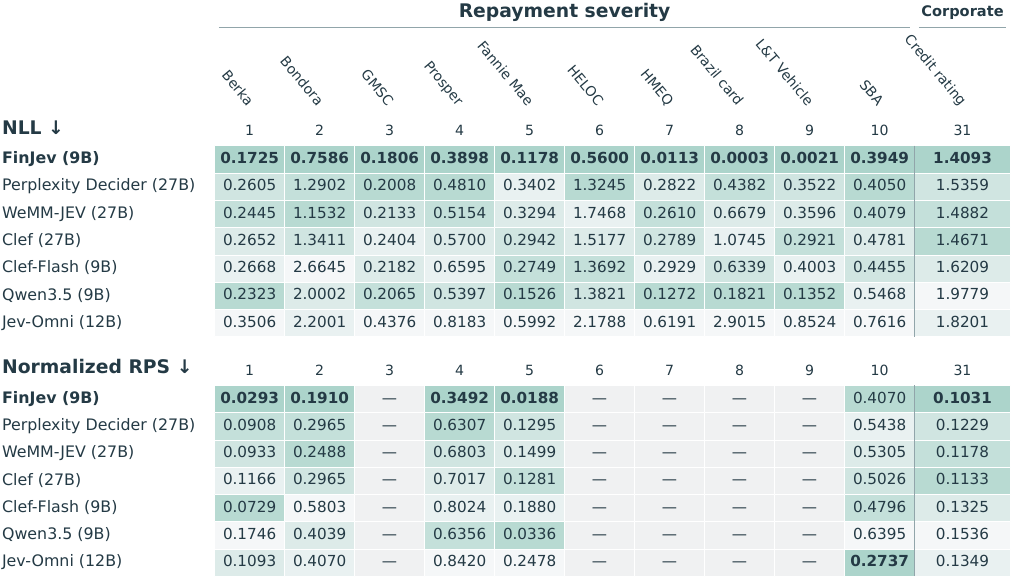}
\caption{\textbf{Performance by ordered-outcome task.} The panels report NLL and normalized RPS for the seven models in the order shown in Table~\ref{tab:ordinal}. Task IDs follow Table~\ref{tab:training-data}. Dashes indicate tasks with interval labels only, for which RPS is undefined. Darker cells indicate a better model rank within a task, and bold values mark the best score.}
\label{fig:ordinal-by-task}
\end{figure}

\noindent\begin{minipage}{\linewidth}
\section{Per-Task Results for Binary and Ordered Questions}
\label{app:per-task}

We examine how consistently \finjev{} improves prediction across individual tasks. Figures~\ref{fig:in-domain-by-task} and~\ref{fig:ordinal-by-task} report the performance of all seven models on binary and ordered questions, respectively.

\begin{figure}[H]
\centering
\includegraphics[width=.96\textwidth]{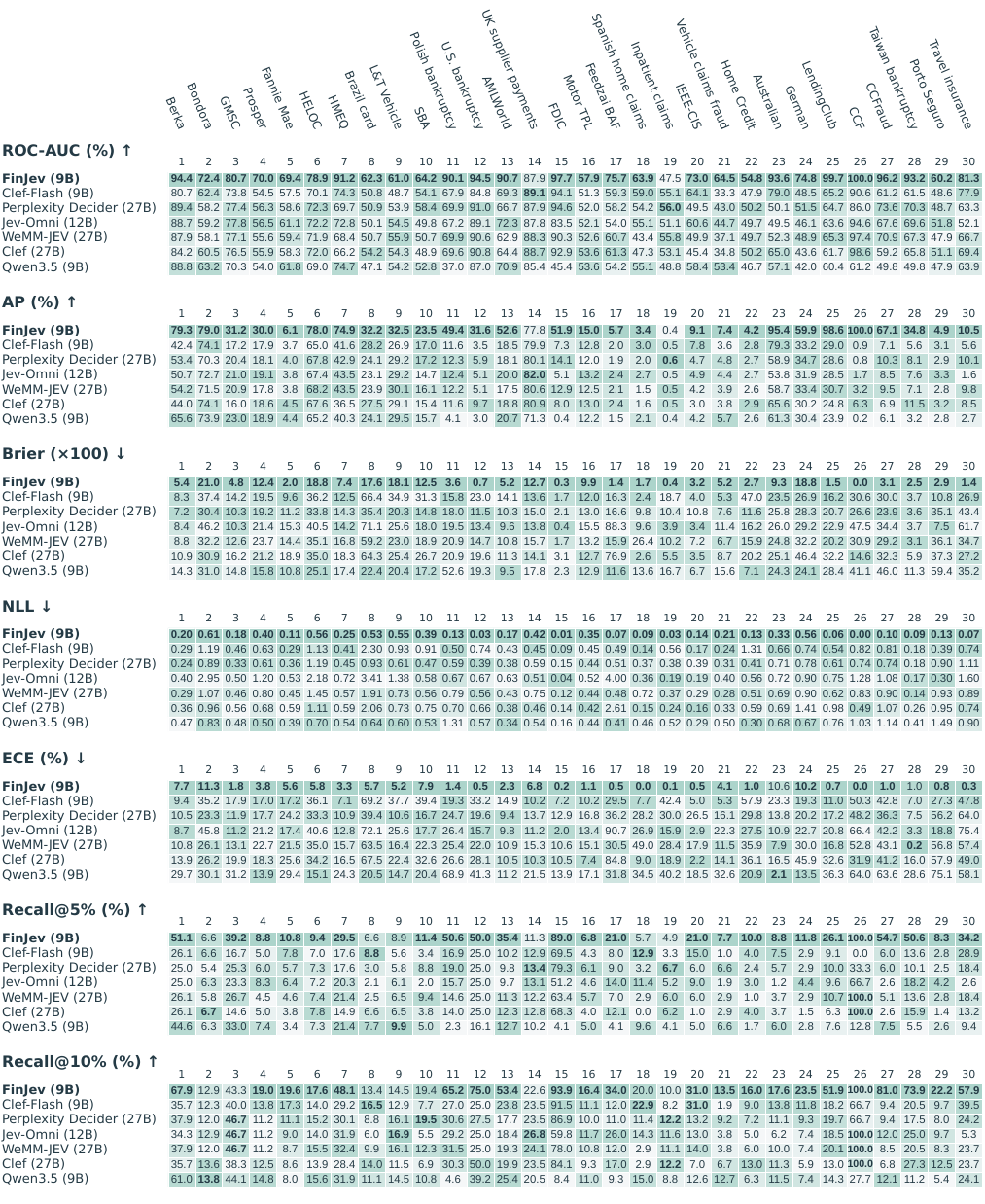}
\caption{\textbf{Performance by binary in-domain task.} The seven panels report the metrics in Table~\ref{tab:main} for the same seven models and 30 tasks. Column IDs follow Table~\ref{tab:training-data}. Darker cells indicate a better model rank within a task, and bold values mark the best score.}
\label{fig:in-domain-by-task}
\end{figure}
\end{minipage}

\section{Performance by Risk Category}
\label{app:categories}

Table~\ref{tab:paired-diagnostics} compares \finjev{}-SFT with Clef-Flash on the five risk categories in Figure~\ref{fig:event-calibration}. The table averages task-level ECE within each category. The curves pool predictions within each probability bin using the task and source weights in Section~\ref{sec:evaluation-protocol}.

\begin{table}[H]
\centering
\small
\caption{\textbf{FinJev vs. Clef-Flash by risk category.} $\Delta$AUC is \finjev{} minus its Clef-Flash (9B) backbone, in percentage points with paired 95\% confidence intervals. Recall is measured at a 10\% review budget per source. ECE is averaged across tasks within each category.}
\label{tab:paired-diagnostics}
\begin{tabular*}{\linewidth}{@{\extracolsep{\fill}}lccccc@{}}
\toprule
& & \multicolumn{2}{c}{Recall $\uparrow$} & \multicolumn{2}{c}{ECE $\downarrow$}\\
\cmidrule(lr){3-4}\cmidrule(l){5-6}
Risk category & $\Delta$AUC [95\% CI] & Clef-Flash & \finjev{} & Clef-Flash & \finjev{}\\
\midrule
Credit risk (15) & $+13.24\,[11.47,14.94]$ & 18.38\% & 27.15\% & 0.2720 & 0.0583\\
Fraud risk (5) & $+20.15\,[17.57,22.83]$ & 24.20\% & 51.90\% & 0.2659 & 0.0122\\
Financial distress (4) & $+16.80\,[13.73,19.92]$ & 40.97\% & 76.98\% & 0.1669 & 0.0077\\
Insurance claims (5) & $+3.80\,[0.40,7.37]$ & 18.26\% & 25.31\% & 0.2706 & 0.0046\\
Money laundering (1) & $+21.34\,[16.25,28.05]$ & 23.84\% & 53.37\% & 0.1494 & 0.0233\\
\midrule
30 binary tasks & $+13.56\,[12.46,14.86]$ & 22.52\% & 38.49\% & 0.2526 & 0.0338\\
\bottomrule
\end{tabular*}
\end{table}

Fine-tuning improves ROC-AUC on 28 of the 30 binary tasks, with varying gains across the five risk categories. At a 10\% review budget, macro recall across fraud tasks rises from 24.20\% for Clef-Flash to 51.90\% for \finjev{}. Insurance claims show the smallest category-level gain in ROC-AUC, at 3.80 percentage points (Table~\ref{tab:paired-diagnostics}).

Probability estimation and risk ranking can improve at different rates or even move in opposite directions. On European inpatient claims, fine-tuning reduces the Brier score from 0.1867 to 0.0045, while ROC-AUC falls from 0.5506 to 0.4748.

\section{Tabular Baselines and Per-Task Comparisons}
\label{app:xgb-samples}

\subsection{XGBoost and LightGBM}
For each binary task, we train XGBoost and LightGBM on the same cases sampled for \finjev{}. Cases sampled repeatedly across epochs are included once per draw. Across the 30 binary tasks, the resulting 753,768 training draws cover 516,910 distinct cases. When a case has both positive and negative outcomes, we create two rows with the same features and weight each row by the observed proportion of its label. For example, if two policies with identical inputs form one case and only one policy has a claim, the two rows each receive a weight of 0.5. This gives 759,840 rows for fitting in total. Table~\ref{tab:xgb-samples} gives the counts for each task. All models are evaluated on the same 39,616 test cases.

We handle missing-value markers and thousands separators before identifying numerical features. For Polish bankruptcy (Task~11), we use 8,457 training draws from each of FinBen and UCI. We match their 26 shared financial ratios by original attribute index and mark fields unavailable in a source as missing. All models score the same 1,737 FinBen test cases for this task.

Both tree models use a maximum depth of 6 and a learning rate of 0.05. We train for up to 1,000 boosting rounds, stopping after 80 rounds without improvement in validation ROC-AUC. If the validation set lacks either outcome class, we use held-out training groups to choose the number of rounds, then refit on all training draws.

\subsection{TabPFN v2}
We use TabPFN v2 with four estimators and the same input columns as the tree models. TabPFN v2 uses labeled training cases as context when making predictions. Since TabPFN v2 requires a single label per context row, we sample a binary label according to the observed outcome frequencies for cases with mixed outcomes. For the 23 tasks with more than 10,000 training rows, we sample 10,000 without replacement, keeping the label proportions as close as possible to the original ones. We use all training rows for the other seven tasks. In total, TabPFN v2 uses 257,423 context rows and is evaluated on the same weighted test cases as the other models.

\begin{table}[H]
\centering
\small
\caption{\textbf{Sample counts for the task-specific tree models.} Unique and Draws give distinct training cases and total draws across epochs. Task IDs follow Table~\ref{tab:training-data}.}
\label{tab:xgb-samples}
\setlength{\tabcolsep}{3pt}
\begin{tabular*}{\columnwidth}{@{\extracolsep{\fill}}rrrr@{\hspace{9pt}}rrrr@{}}
\toprule
ID & Unique & Draws & Test & ID & Unique & Draws & Test\\
\midrule
1 & 328 & 984 & 286 & 16 & 33,807 & 57,489 & 2,000\\
2 & 13,100 & 17,805 & 512 & 17 & 58,412 & 60,000 & 2,000\\
3 & 16,924 & 17,805 & 512 & 18 & 6,913 & 20,739 & 2,000\\
4 & 14,350 & 17,805 & 512 & 19 & 1,362 & 4,086 & 2,000\\
5 & 50,418 & 51,708 & 2,000 & 20 & 20,772 & 37,449 & 2,000\\
6 & 8,890 & 26,670 & 512 & 21 & 692 & 2,076 & 2,000\\
7 & 5,376 & 15,000 & 456 & 22 & 17,670 & 17,805 & 2,000\\
8 & 37,298 & 60,000 & 512 & 23 & 482 & 1,446 & 139\\
9 & 51,520 & 60,000 & 512 & 24 & 640 & 1,920 & 200\\
10 & 53,536 & 60,000 & 1,536 & 25 & 8,956 & 17,805 & 2,000\\
11 & 9,215 & 16,914 & 1,737 & 26 & 7,935 & 23,805 & 2,000\\
12 & 8,064 & 8,456 & 512 & 27 & 7,066 & 21,198 & 2,000\\
13 & 29,464 & 30,000 & 2,000 & 28 & 4,114 & 8,455 & 1,365\\
14 & 4,240 & 12,720 & 313 & 29 & 8,332 & 24,996 & 2,000\\
15 & 28,765 & 33,825 & 2,000 & 30 & 8,269 & 24,807 & 2,000\\
\bottomrule
\end{tabular*}
\end{table}

\subsection{Per-task ROC-AUC differences}
\begin{figure}[H]
\centering
\includegraphics[width=\textwidth]{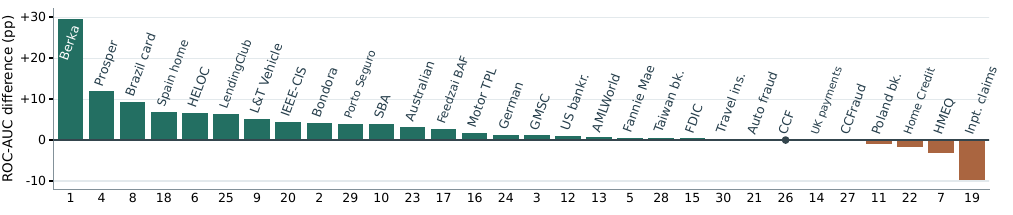}
\caption{\textbf{ROC-AUC differences against task-specific XGBoost.} Bars show \finjev{} minus XGBoost for the 30 binary tasks, sorted by the estimated difference. The x-axis gives task IDs, and labels show abbreviated task names (Table~\ref{tab:training-data}).}
\label{fig:xgboost-task-deltas}
\end{figure}

\begin{figure}[H]
\centering
\includegraphics[width=\textwidth]{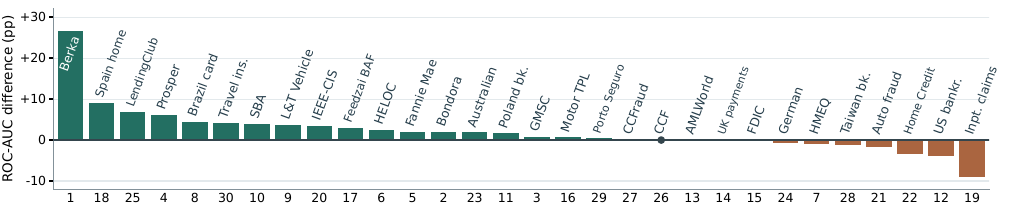}
\caption{\textbf{ROC-AUC differences against task-specific LightGBM.} Bars show \finjev{} minus LightGBM in percentage points for the 30 binary tasks, sorted by the estimated difference. The x-axis gives task IDs, and labels show abbreviated task names (Table~\ref{tab:training-data}).}
\label{fig:lightgbm-task-deltas}
\end{figure}

\begin{figure}[H]
\centering
\includegraphics[width=\textwidth]{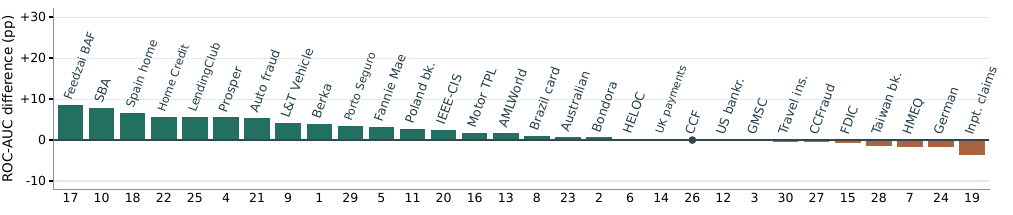}
\caption{\textbf{ROC-AUC differences against TabPFN v2.} Bars show \finjev{} minus TabPFN v2 in percentage points for the 30 binary tasks, sorted by the estimated difference. The x-axis gives task IDs, and labels show abbreviated task names (Table~\ref{tab:training-data}).}
\label{fig:tabpfn-task-deltas}
\end{figure}

\finjev{} achieves higher ROC-AUC than XGBoost, LightGBM, and TabPFN v2 on 23, 19, and 20 of the 30 binary tasks, respectively. Figures~\ref{fig:xgboost-task-deltas}--\ref{fig:tabpfn-task-deltas} break down the comparisons in Section~\ref{sec:tabular-comparison} by task. Each bar gives the difference in percentage points for one task. Positive values favor \finjev{}.

\section{Multi-Task vs. Single-Task Fine-Tuning}
\label{app:single-task-results}

\begin{figure}[H]
\centering
\includegraphics[width=\textwidth]{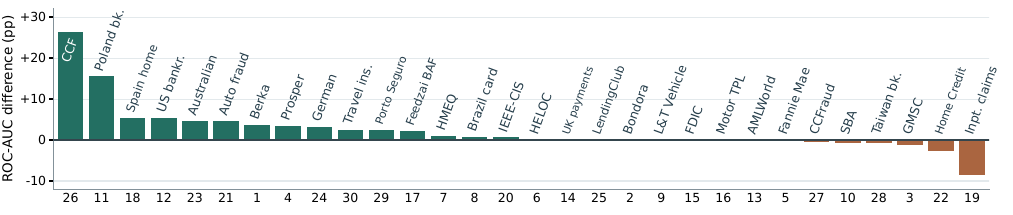}
\caption{\textbf{ROC-AUC differences against single-task LoRA.} Bars show \finjev{} minus single-task LoRA in percentage points, sorted by the estimated difference. Task IDs follow Table~\ref{tab:training-data}.}
\label{fig:single-task-lora-deltas}
\end{figure}

Each single-task adapter uses the cases sampled for its task across the three \finjev{} training epochs. We evaluate the final checkpoint of each single-task adapter on the corresponding task's test questions, using the same evaluation protocol as \finjev{}. Joint fine-tuning achieves higher ROC-AUC on 18 of the 30 tasks, with the largest gains on CCF credit card fraud detection and Polish corporate bankruptcy (Figure~\ref{fig:single-task-lora-deltas}).

\section{Ablation of Supervised Loss Terms}
\label{app:loss-ablation}

To assess the contribution of each supervised loss term, we remove one term at a time and compare the resulting model with the full \finjev{}-SFT model. All variants use the same Clef-Flash (9B) backbone, training data, and three-epoch schedule of 11,859 steps. The ablation runs use seed 42 across two training clusters.

\begin{table}[H]
\centering
\small
\caption{\textbf{Ablation of the supervised loss terms.} Binary metrics average over 30 tasks. Repayment severity NLL covers ten tasks, and RPS covers the five with exact labels. Both credit rating metrics use all 298 cases with exact labels.}
\label{tab:loss-ablation}
\begin{tabular*}{\textwidth}{@{\extracolsep{\fill}}lrrrrrrr@{}}
\toprule
 & \multicolumn{3}{c}{Binary outcomes} & \multicolumn{2}{c}{Repayment severity} & \multicolumn{2}{c}{Corporate credit rating}\\
\cmidrule(lr){2-4}\cmidrule(lr){5-6}\cmidrule(l){7-8}
Variant & ROC-AUC $\uparrow$ & NLL $\downarrow$ & Brier $\downarrow$ & NLL $\downarrow$ & RPS $\downarrow$ & NLL $\downarrow$ & RPS $\downarrow$\\
\midrule
\finjev{}-SFT (Full) & \textbf{0.7805} & 0.2302 & 0.0689 & 0.2588 & 0.1990 & 1.4093 & 0.1031\\
w/o BCE & 0.7611 & 0.2475 & 0.0711 & 0.2576 & 0.1957 & 1.4468 & 0.1035\\
w/o Brier & 0.7789 & 0.2296 & 0.0688 & 0.2574 & 0.1948 & 1.4282 & 0.1045\\
w/o Interval NLL & 0.7779 & 0.2301 & 0.0692 & 0.5276 & 0.1768 & 1.3173 & 0.0990\\
w/o RPS & 0.7794 & 0.2309 & 0.0692 & 0.2615 & 0.2423 & 1.3820 & 0.1014\\
\bottomrule
\end{tabular*}
\end{table}

Table~\ref{tab:loss-ablation} reports the results of removing individual supervised loss terms. Removing BCE worsens binary ranking and probability prediction. ROC-AUC falls by 1.94 percentage points and NLL rises from 0.2302 to 0.2475. Removing Brier loss weakens binary ranking, reducing ROC-AUC by 0.16 percentage points. Removing interval NLL worsens the severity NLL on all ten tasks, raising the macro NLL from 0.2588 to 0.5276. Removing RPS worsens severity predictions on all five tasks with exact labels, raising the macro RPS from 0.1990 to 0.2423.

For corporate credit rating, removing interval NLL lowers NLL from 1.4093 to 1.3173 and RPS from 0.1031 to 0.0990. All 298 rating labels are exact, so RPS still provides supervision for every rating case. For repayment severity, only 775 of 7,350 questions have exact labels. For interval-only labels, interval NLL is the sole source of direct supervision.

\section{Budget-Aware GRPO Experiments}
\label{app:budget-comparison}

We also examine whether optimizing review recall affects probability quality. Across the 30 binary tasks, probability quality remains largely unchanged after budget-aware GRPO, with macro ECE ($0.0338 \rightarrow 0.0330$), Brier score ($0.0689 \rightarrow 0.0692$), and NLL ($0.2302 \rightarrow 0.2310$).

\subsection{Effect of supervised initialization}

To assess the role of supervised initialization, we apply budget-aware GRPO to Clef-Flash and \finjev{}-SFT for 500 updates using the same 250 randomly shuffled queues (Table~\ref{tab:budget-full}). At a 10\% review budget, GRPO achieves a recall of 24.44\% when initialized from Clef-Flash and 39.20\% when initialized from \finjev{}-SFT.

\begin{table}[H]
\centering
\caption{\textbf{Effect of supervised initialization with shuffled queues.} We compare each starting model with its checkpoint after the same 500 GRPO updates. We average each metric over the 30 binary tasks in the main test set. R@5\% and R@10\% denote recall at 5\% and 10\% review budgets.}
\label{tab:budget-full}
\small
\begin{tabular*}{\textwidth}{@{\extracolsep{\fill}}lrrr@{}}
\toprule
Model (9B) & ROC-AUC $\uparrow$ & R@5\% $\uparrow$ & R@10\% $\uparrow$\\
\midrule
Clef-Flash & 0.6449 & 11.94\% & 22.52\%\\
Clef-Flash + GRPO & 0.6597 & 15.26\% & 24.44\%\\
\midrule
\finjev{}-SFT & 0.7805 & 26.33\% & 38.49\%\\
\finjev{}-GRPO & \textbf{0.7807} & \textbf{26.51\%} & \textbf{39.20\%}\\
\bottomrule
\end{tabular*}
\end{table}

\subsection{Reward and sampling ablations}
\label{app:grpo-ablations}

We examine how review recall depends on the reward design, the queue sampling strategy, the number of cases ranked together (queue size), and the number of rankings sampled per queue (rollouts). A larger queue allows more cases to compete for review, whereas additional rollouts let the model explore more rankings of the same cases. Each run starts from \finjev{}-SFT and uses 500 updates on 250 queues.

\begin{table}[H]
\centering
\small
\caption{\textbf{Budget-aware GRPO ablations on the main test set.} We average each metric over 30 binary tasks. The default configuration uses the linear rank term, task-balanced queue sampling, up to 128 cases per queue, and 128 rollouts per queue in groups of 16. Bold indicates the best value within each comparison.}
\label{tab:grpo-ablations}
\setlength{\tabcolsep}{3pt}
\begin{tabular*}{\textwidth}{@{\extracolsep{\fill}}lcrrr@{}}
\toprule
Variant & Value & ROC-AUC $\uparrow$ & R@5\% $\uparrow$ & R@10\% $\uparrow$\\
\midrule
\multirow{2}{*}{Reward Design} & w/ Rank Term (default) & \textbf{0.7831} & \textbf{26.86\%} & \textbf{39.10\%}\\
 & w/o Rank Term & 0.7802 & 26.83\% & 38.97\%\\
\midrule
\multirow{2}{*}{Queue Sampling} & Task-balanced (default) & \textbf{0.7831} & \textbf{26.86\%} & 39.10\%\\
 & Shuffled & 0.7807 & 26.51\% & \textbf{39.20\%}\\
\midrule
\multirow{5}{*}{Queue Size} & 16 & 0.7800 & 26.73\% & 38.46\%\\
 & 64 & \textbf{0.7833} & 26.72\% & 38.30\%\\
 & 128 (default) & 0.7831 & 26.86\% & 39.10\%\\
 & 256 & 0.7820 & \textbf{26.96\%} & \textbf{39.53\%}\\
 & 512 & 0.7831 & 26.72\% & 38.76\%\\
\midrule
\multirow{5}{*}{Rollouts} & 16 & 0.7807 & 26.53\% & 39.06\%\\
 & 64 & 0.7812 & 26.67\% & \textbf{39.20\%}\\
 & 128 (default) & 0.7831 & 26.86\% & 39.10\%\\
 & 256 & 0.7811 & 26.88\% & 38.86\%\\
 & 512 & \textbf{0.7833} & \textbf{26.98\%} & 38.92\%\\
\bottomrule
\end{tabular*}
\end{table}

The linear rank term rewards moving a positive case ahead of a negative case even when neither crosses a review cutoff. Its contribution is most apparent in overall ranking quality. Macro ROC-AUC is 0.7831 with the rank term and 0.7802 without it, while recall improves slightly with the rank term.

When we shuffle all queues, tasks with more cases tend to contribute more updates. Task-balanced sampling gives each task a similar number of updates, consistent with the equal weight each task receives in evaluation. Compared with shuffled queues, task-balanced sampling yields higher macro ROC-AUC. The effect on recall depends on the review budget, with R@5\% rising by 0.35 percentage points and R@10\% falling by 0.10 percentage points.

Larger queues allow more cases to compete for review but require more model evaluations per update. Recall at both budgets peaks at a queue size of 256 and falls at 512. The default limit of 128 offers a good balance between recall and training cost. It achieves an R@10\% of 39.10\%, close to the peak of 39.53\%, while scoring roughly half as many cases per update.

Additional rollouts let the model explore more rankings without scoring additional cases. R@10\% peaks at 64 rollouts, whereas R@5\% continues to improve through 512. The default of 128 rollouts already achieves 26.86\% recall at the smaller budget, close to the 26.98\% obtained with four times as many rankings.

\section{Fine-Tuning Qwen3.5 (9B)}
\label{app:qwen-finetuning}

To examine whether the benefits of multi-task SFT extend to a general-purpose language model, we fine-tune Qwen3.5 (9B) using LoRA with the same training cases and loss (Section~\ref{sec:sft-loss}) as \finjev{}-SFT. For both models, we select the supervised checkpoint with the highest validation macro ROC-AUC (Appendix~\ref{app:training}). Qwen3.5 achieves its highest validation score of 0.7607 at step 10,000, and \finjev{}-SFT achieves 0.7629 at step 11,859. We compare the two on the same 39,616 binary in-domain questions and 7,648 ordered questions. Qwen3.5 uses candidate scoring in BF16, and \finjev{}-SFT uses its decision interface in FP16.

\begin{table}[H]
\centering
\small
\caption{\textbf{Comparison of fine-tuned Qwen3.5 and \finjev{}-SFT.} Binary results are macro-averaged across 30 tasks. The ordered macro gives equal weight to repayment severity and corporate credit rating. Normalized RPS uses exact labels. R@5\% and R@10\% are recall at review budgets of 5\% and 10\%.}
\label{tab:qwen-finetuning}
\setlength{\tabcolsep}{3pt}
\begin{tabular*}{\textwidth}{@{\extracolsep{\fill}}lrrrrrrr@{}}
\toprule
\multicolumn{8}{@{}l}{\textit{(a) Binary in-domain questions}}\\
\midrule
Model & ROC-AUC $\uparrow$ & AP $\uparrow$ & Brier $\downarrow$ & NLL $\downarrow$ & ECE $\downarrow$ & R@5\% $\uparrow$ & R@10\% $\uparrow$\\
\midrule
Qwen3.5 (9B) + SFT & 0.7739 & 0.4027 & 0.0700 & 0.2328 & 0.0365 & 25.72\% & 37.05\%\\
\finjev{}-SFT (9B) & \textbf{0.7805} & \textbf{0.4156} & \textbf{0.0689} & \textbf{0.2302} & \textbf{0.0338} & \textbf{26.33\%} & \textbf{38.49\%}\\
\bottomrule
\end{tabular*}

\smallskip
\begin{tabular*}{\textwidth}{@{\extracolsep{\fill}}lrrrrrr@{}}
\toprule
\multicolumn{7}{@{}l}{\textit{(b) Ordered in-domain questions}}\\
\midrule
 & \multicolumn{2}{c}{Repayment severity} & \multicolumn{2}{c}{Corporate credit rating} & \multicolumn{2}{c}{Ordered macro}\\
\cmidrule(lr){2-3}\cmidrule(lr){4-5}\cmidrule(l){6-7}
Model & NLL $\downarrow$ & RPS $\downarrow$ & NLL $\downarrow$ & RPS $\downarrow$ & NLL $\downarrow$ & RPS $\downarrow$\\
\midrule
Qwen3.5 (9B) + SFT & 0.2601 & 0.2112 & \textbf{1.3724} & \textbf{0.0969} & \textbf{0.8163} & 0.1540\\
\finjev{}-SFT (9B) & \textbf{0.2588} & \textbf{0.1990} & 1.4093 & 0.1031 & 0.8340 & \textbf{0.1511}\\
\bottomrule
\end{tabular*}
\end{table}

On binary in-domain questions, \finjev{}-SFT leads by 0.66 percentage points in macro ROC-AUC and by 1.44 points in recall at a 10\% review budget. On ordered questions, fine-tuned Qwen3.5 achieves lower macro NLL and \finjev{}-SFT achieves lower macro RPS (Table~\ref{tab:qwen-finetuning}).

\section{Limitations}
\label{sec:limits}

Fine-tuning \finjev{} on GPUs requires substantially more computation than fitting task-specific XGBoost models on CPUs. Event rates, outcome definitions, and prediction horizons can vary across financial institutions. Before deployment, each institution should validate \finjev{}'s probability estimates and decision thresholds on its own data.

\section{Per-Task Question and Answer Examples}
\label{app:task-qa}

\subsection{Examples by Task and Source}
\label{app:qa-by-task}

Table~\ref{tab:task-qa} shows one test case for each in-domain task and held-out source. Each state excerpt shows selected model inputs, with some numerical values rounded. For ten repayment tasks, we show two questions about the same case. The \texttt{noul} question asks whether the borrower will experience repayment difficulties, while the \texttt{score} question asks about the severity of the repayment outcome. A range in the answer gives the levels consistent with the observed outcome (Section~\ref{sec:risk-scoring}). Rows marked \emph{(from FinBen)} use FinBen test cases. Task IDs follow Table~\ref{tab:training-data}.

\begingroup
\fontsize{7.5}{8.7}\selectfont
\setlength{\tabcolsep}{1.4pt}
\setlength{\LTcapwidth}{\textwidth}
\setlength{\LTpre}{4pt}
\setlength{\LTpost}{4pt}
\renewcommand{\arraystretch}{.93}
\definecolor{qa-noul}{HTML}{1E4F91}
\definecolor{qa-score}{HTML}{8A3D13}
\newlength{\qaquestionwidth}
\newlength{\qaoptionswidth}
\newlength{\qaanswerwidth}
\setlength{\qaquestionwidth}{.285\textwidth}
\setlength{\qaoptionswidth}{.087\textwidth}
\setlength{\qaanswerwidth}{.080\textwidth}
\newcolumntype{Y}[1]{>{\raggedright\arraybackslash}p{#1}}
\newcommand{\fromfinben}{\newline\textit{(from FinBen)}}
\newcommand{\qatype}[1]{\textcolor{qa-#1}{\texttt{\bfseries #1}}\,}
\newcommand{\exampleqa}[7][noul]{#2 & #3 & #4 & \qatype{#1}#5 & #6 & #7\\}
\newcommand{\pairedqa}[7]{#1 & #2 & #3 &
  \multicolumn{3}{p{\dimexpr\qaquestionwidth+\qaoptionswidth+\qaanswerwidth+4\tabcolsep\relax}@{}}{%
    \begin{tabular}[t]{@{}Y{\qaquestionwidth}Y{\qaoptionswidth}Y{\qaanswerwidth}@{}}
      \qatype{noul}#4 & #5 & #6\\
      \qatype{score}How will the repayment of this credit turn out? & Levels 1--4 & #7
    \end{tabular}%
  }\\}
\begin{longtable}{@{}cY{.145\textwidth}Y{.352\textwidth}Y{\qaquestionwidth}Y{\qaoptionswidth}Y{\qaanswerwidth}@{}}
\caption{\textbf{Question-and-answer examples by task.} Each question is shown with its answer options and observed test label.}
\label{tab:task-qa}\\
\toprule
ID & Task & State excerpt & Question & Options & Answer\\
\midrule
\endfirsthead
\caption[]{\textbf{Question-and-answer examples by task (continued).}}\\
\toprule
ID & Task & State excerpt & Question & Options & Answer\\
\midrule
\endhead
\bottomrule
\endfoot

\pairedqa{1}{Berka}
  {Loan amount 63,972 CZK, Term (months) 36, Monthly payment 1,777 CZK, Average monthly inflow 9,251 CZK.}
  {Will this client have difficulty repaying the loan?}
  {Yes, No}
  {Yes.}
  {Levels~2--4.}

\pairedqa{2}{Bondora}
  {Loan amount EUR 2,395, Loan term (months) 60, Monthly income EUR 1,900, Debt-to-income ratio 55\%.}
  {Will this applicant have difficulty repaying the loan?}
  {Yes, No}
  {No.}
  {Level~2.}

\pairedqa{3}{Give Me Some Credit}
  {Open credit lines and loans 13, Times 30--59 days overdue in the past two years 0, Revolving utilization 96\%, Times 90+ days overdue in the past two years 0.}
  {Will this borrower have difficulty repaying their debts?}
  {Yes, No}
  {Yes.}
  {Levels~3--4.}

\pairedqa{4}{Prosper}
  {Loan amount \$10,000, Open revolving accounts 5, Revolving balance \$6,851, Debt-to-income ratio 45\%.}
  {Will this applicant have difficulty repaying the loan?}
  {Yes, No}
  {No.}
  {Levels~1--3.}

\pairedqa{5}{Fannie Mae}
  {Mortgage term (months) 360, Loan purpose cash-out refinance, Mortgage amount \$33,000, Loan-to-value ratio 51\%.}
  {Will these borrowers have difficulty repaying the mortgage?}
  {Yes, No}
  {Yes.}
  {Levels~3--4.}

\pairedqa{6}{FICO HELOC}
  {Total credit accounts 62, Accounts ever 90 days delinquent or derogatory 0, Revolving balance as percent of limit 2\%, Credit inquiries in six months 3.}
  {Will this applicant have difficulty repaying the credit line?}
  {Yes, No}
  {No.}
  {Levels~1--2.}

\pairedqa{7}{HMEQ}
  {Home equity loan amount \$15,000, Loan purpose debt consolidation, Existing mortgage balance \$57,900, Property value \$88,200.}
  {Will this applicant have difficulty repaying the loan?}
  {Yes, No}
  {Yes.}
  {Levels~2--4.}

\pairedqa{8}{Brazil card repayment}
  {Monthly income R\$700, Credit cards held none, Other monthly income R\$0, Bank accounts 1.}
  {Will this applicant have difficulty repaying the card debt?}
  {Yes, No}
  {No.}
  {Levels~1--2.}

\pairedqa{9}{L\&T vehicle loan}
  {Amount disbursed INR 79,000, Vehicle cost INR 107,099, Loan-to-value ratio 75\%, Overdue accounts 0.}
  {Will this borrower have difficulty repaying the loan?}
  {Yes, No}
  {Yes.}
  {Levels~2--4.}

\pairedqa{10}{SBA loan}
  {Approved loan amount \$12,000, Share guaranteed by the SBA 85\%, Employees 1, Revolving credit line yes.}
  {Will this business have difficulty repaying the loan?}
  {Yes, No}
  {No.}
  {Levels~1--3.}

\exampleqa{11}{Polish corporate bankruptcy\fromfinben}
  {Net profit divided by total assets -0.09588, Liabilities divided by total assets 1.16, Current assets divided by short-term liabilities 0.5714, Retained earnings divided by assets -0.6485.}
  {Predict whether the company will face bankruptcy based on the financial profile attributes provided in the following text.}
  {no, yes}
  {yes.}

\exampleqa{12}{U.S. corporate bankruptcy}
  {Current ratio 3.063, Liabilities divided by assets 0.5335, Fiscal year 2006, Net profit margin 0.07712.}
  {Will this company have difficulty repaying its debts?}
  {Yes, No}
  {No.}

\exampleqa{13}{AMLWorld}
  {Days observed 28, Payments sent 2, Amount sent \$11,520, Distinct recipients 2.}
  {Is this customer a high money-laundering risk?}
  {Yes, No}
  {Yes.}

\exampleqa{14}{UK supplier payments}
  {Days to pay in the latest report 16, Late supplier payments in that report (percent) 6, Days to pay in the previous report 17, Late payments in that report (percent) 5.}
  {Will at least 30 percent of the supplier payments due in the target reporting period miss their contractually agreed payment deadline?}
  {Yes, No}
  {No.}

\exampleqa{15}{FDIC bank failure}
  {Deposits (percent of assets) 98.21, Equity capital (percent of assets) 1.523, Total assets (thousand USD) 481,589, Noncurrent loans and leases (percent of assets) 5.888.}
  {Will this insured US bank be closed as a failed bank within the next 12 months?}
  {Yes, No}
  {Yes.}

\exampleqa{16}{Motor third-party liability claims}
  {Portfolio Belgium, Vehicle age (years) 5, Power (kW) 43, Bonus-malus level 0, Vehicle use private.}
  {Will this motor third-party liability policy have at least one claim in one year of coverage?}
  {Yes, No}
  {No.}

\exampleqa{17}{Feedzai bank account opening fraud}
  {Application channel Browser, Applications from the postal area in four weeks 728, Name-to-email similarity 0.857, Application from outside the bank's country no.}
  {Is this bank account opening application fraudulent?}
  {Yes, No}
  {Yes.}

\exampleqa{18}{Spanish homeowners claims}
  {Customer tenure (years) 10.26, Apartment no, Annual premium payment yes, Policyholder age (years) 52.}
  {Will this homeowners policy incur a positive claim cost during the policy year?}
  {Yes, No}
  {No.}

\exampleqa{19}{European inpatient claims}
  {Age at coverage start 53.1, Policy role contract\_owner, Recorded sex M.}
  {Will this member incur a positive covered inpatient claim amount during about 18 months of coverage?}
  {Yes, No}
  {Yes.}

\exampleqa{20}{IEEE-CIS payment fraud}
  {Transaction amount (USD) 100, Card type credit, Product category R, Card network visa.}
  {Is this e-commerce payment transaction fraudulent?}
  {Yes, No}
  {No.}

\exampleqa{21}{Vehicle claims fraud}
  {Deductible 400, Vehicle age band (years) more than 7, Policy type Sedan - Collision, Days from policy start to claim report more than 30.}
  {Will this reported motor insurance claim be flagged as fraudulent?}
  {Yes, No}
  {Yes.}

\exampleqa{22}{Home Credit default}
  {Loan amount (source units) 40,000, Number of instalments 12, Monthly annuity (source units) 4,203.2, Credit type CAL.}
  {Will the applicant default on this credit case during the lender's outcome observation window?}
  {Yes, No}
  {No.}

\exampleqa{23}{Australian credit approval\fromfinben}
  {Anonymized field A2 17.42, Anonymized field A4 2, Anonymized field A8 0, Anonymized field A9 0.}
  {Assess the creditworthiness of a customer using the following table attributes for financial status.}
  {good, bad}
  {bad.}

\exampleqa{24}{German credit\fromfinben}
  {Loan duration (months) 6, Credit amount 1169, Credit history code A34, Savings code A65.}
  {Assess the creditworthiness of a customer using the following table attributes for financial status.}
  {good, bad}
  {good.}

\exampleqa{25}{LendingClub\fromfinben}
  {Loan purpose debt\_consolidation, Instalment amount 535.5, Loan amount 21,000, Interest rate 18.2\%.}
  {Assess the client's loan status based on the following loan records from Lending Club.}
  {good, bad}
  {bad.}

\exampleqa{26}{CCF card fraud\fromfinben}
  {Transaction amount 1.5, Anonymized feature V1 -0.414, Anonymized feature V2 0.6, Anonymized feature V3 1.65.}
  {Detect the credit card fraud using the following financial table attributes.}
  {no, yes}
  {no.}

\exampleqa{27}{CCFraud profile\fromfinben}
  {Number of cards 1, Transaction count 100, Credit balance 8,000, Credit limit 7.}
  {Detect the credit card fraud with the following financial profile.}
  {good, bad}
  {bad.}

\exampleqa{28}{Taiwanese corporate bankruptcy\fromfinben}
  {Operating gross margin 0.614, Operating profit rate 0.999, Current ratio 0.006, Debt ratio 0.104.}
  {Will this company go bankrupt?}
  {Yes, No}
  {No.}

\exampleqa{29}{Porto Seguro motor claims\fromfinben}
  {Anonymized individual feature ps\_ind\_01 4, Anonymized vehicle feature ps\_car\_11\_cat 29, Anonymized feature ps\_ind\_03 5, Anonymized feature ps\_car\_12 0.42.}
  {Identify whether or not to files a claim for the auto insurance policy holder using the following table attributes about individual financial profile.}
  {yes, no}
  {yes.}

\exampleqa{30}{Travel insurance claims\fromfinben}
  {Trip duration (days) 32, Distribution channel Online, Net sales 28, Commission 0.}
  {Identify the claim status of insurance companies using the following table attributes for travel insurance status.}
  {yes, no}
  {no.}

\exampleqa[score]{31}{Corporate credit rating}
  {Current ratio 2.18, Debt ratio 0.429, Sector Consumer Services, Operating profit margin 0.0465.}
  {Which credit rating will the agency assign to this company?}
  {AAA or AA, A, BBB, BB, B, CCC or below}
  {B.}

\midrule
\multicolumn{6}{c}{\textit{Held-out data sources}}\\
\cmidrule(lr){1-6}
\exampleqa{O1}{French motor third-party liability}
  {Vehicle age (years) 10, Power class 9, Driver age (years) 47, Bonus-malus index 50.}
  {Will this motor third-party liability policy have at least one claim in one year of coverage?}
  {Yes, No}
  {Yes.}

\exampleqa{O2}{CardSim payment fraud}
  {Payment amount (USD) 36.01, Channel remote, Card type credit, Payer-to-merchant distance (simulator units) 108.2.}
  {Is this debit or credit card payment fraudulent?}
  {Yes, No}
  {Yes.}

\end{longtable}
\endgroup

For each test case, the model receives a structured request containing the \texttt{state} and \texttt{questions} fields. \finjev{} and Clef-Flash use the native Clef decision head to score the candidate answers, while Qwen3.5 obtains answer probabilities by applying softmax over the logits of the allowed option tokens. The other decision models use their released scoring interfaces.

\noindent\begin{minipage}{\linewidth}
\subsection{Complete Scoring Request}
\label{app:request-format}

To illustrate how \finjev{} scores multiple questions in a single forward pass, we provide the complete input request for the Berka loan in Table~\ref{tab:task-qa}. The \texttt{noul} question has implicit Yes and No options, and the \texttt{score} question supplies four ordered repayment levels.

\begin{questionbox}{Complete Request Example (Berka)}
\begingroup
\small\ttfamily\raggedright
\setlength{\parskip}{0pt}
\newcommand{\requestline}[2]{%
  \hangindent=\dimexpr#1em+1em\relax\hangafter=1
  \noindent\hspace*{#1em}#2\par}
\requestline{0}{\{}
\requestline{1}{"state": \{}
\requestline{2}{"case": \{}
\requestline{3}{"client": \{"age": 50, "gender": "male", "district": "Brno - venkov (south Moravia)"\},}
\requestline{3}{"account": \{"months\char95\relax since\char95\relax opened": 4, "holders": 1, "statement": "statement after each transaction", "credit\char95\relax card": "none", "transactions\char95\relax before\char95\relax loan": 11, "average\char95\relax monthly\char95\relax inflow": "9,251 CZK", "average\char95\relax monthly\char95\relax outflow": "1,440 CZK", "average\char95\relax balance": "21,532 CZK", "cash\char95\relax withdrawals\char95\relax share\char95\relax of\char95\relax outflow": "100\%", "pension\char95\relax received": false, "average\char95\relax monthly\char95\relax household\char95\relax payments": "0 CZK"\},}
\requestline{3}{"loan": \{"amount": "63,972 CZK", "months": 36, "monthly\char95\relax payment": "1,777 CZK", "granted": "November 1997"\},}
\requestline{3}{"red\char95\relax flags": \{"overdraft\char95\relax exceeded": \{"definition": "a negative account balance before the loan", "status": "absent", "evidence": "0 of 5 months with a negative balance, lowest balance 300 CZK"\}, "sanction\char95\relax interest": \{"definition": "penalty interest charged for a negative account balance before the loan", "status": "absent", "evidence": "penalty interest charged 0 times"\}, "instalment\char95\relax to\char95\relax income": \{"definition": "monthly loan payment over average monthly inflow to the account among the top 5\% of borrowers", "status": "absent", "evidence": "monthly payment 19\% of average monthly inflow"\}, "income\char95\relax decrease": \{"definition": "average monthly inflow of the last 3 months relative to the earlier months among the lowest 5\% of borrowers", "status": "absent", "evidence": "inflow of the last 3 months 152\% of the earlier months"\}\}}
\requestline{2}{\}}
\requestline{1}{\},}
\requestline{1}{"questions": \{}
\requestline{2}{"q": \{}
\requestline{3}{"type": "noul",}
\requestline{3}{"instructions": "You are an expert credit risk analyst at a retail bank. \textasciigrave{}case.client\textasciigrave{} describes the account owner and the owner\textquotesingle{}s district. \textasciigrave{}case.account\textasciigrave{} summarises the account\textquotesingle{}s transactions before the loan was granted. \textasciigrave{}case.loan\textasciigrave{} describes the loan. Code has checked the account history against early-warning indicators of the European Banking Authority; the results are in \textasciigrave{}case.red\char95\relax flags\textasciigrave{}. Will this client have difficulty repaying the loan?"}
\requestline{2}{\},}
\requestline{2}{"severity": \{}
\requestline{3}{"type": "score",}
\requestline{3}{"instructions": "You are an expert credit risk analyst at a retail bank. \textasciigrave{}case.client\textasciigrave{} describes the account owner and the owner\textquotesingle{}s district. \textasciigrave{}case.account\textasciigrave{} summarises the account\textquotesingle{}s transactions before the loan was granted. \textasciigrave{}case.loan\textasciigrave{} describes the loan. Code has checked the account history against early-warning indicators of the European Banking Authority; the results are in \textasciigrave{}case.red\char95\relax flags\textasciigrave{}. How will the repayment of this credit turn out?",}
\requestline{3}{"criteria": [}
\requestline{4}{"performing: every payment made as agreed, no past-due payment over the documented outcome window",}
\requestline{4}{"past due but not in default: payments late, without a confirmed default over the documented outcome window",}
\requestline{4}{"in default without a credit loss: default occurred and full recovery without a credit loss is confirmed",}
\requestline{4}{"in default with a confirmed credit loss: a principal loss or write-off is documented"}
\requestline{3}{]}
\requestline{2}{\}}
\requestline{1}{\}}
\requestline{0}{\}}
\endgroup
\end{questionbox}
\end{minipage}

\end{document}